\documentclass{article} % For LaTeX2e
\usepackage{iclr2027_conference,times}

\usepackage{amsmath,amsfonts,bm}

\def\eqref#1{equation~\ref{#1}}
\def\1{\bm{1}}

\DeclareMathAlphabet{\mathsfit}{\encodingdefault}{\sfdefault}{m}{sl}
\SetMathAlphabet{\mathsfit}{bold}{\encodingdefault}{\sfdefault}{bx}{n}

\newcommand{\E}{\mathbb{E}}

\newcommand{\R}{\mathbb{R}}

\DeclareMathOperator*{\argmin}{arg\,min}

\iclrfinalcopy

\usepackage{hyperref}
\usepackage{url}
\usepackage[utf8]{inputenc} % allow utf-8 input
\usepackage[T1]{fontenc}    % use 8-bit T1 fonts
\usepackage{hyperref}       % hyperlinks
\usepackage{url}            % simple URL typesetting
\usepackage{booktabs}       % professional-quality tables
\usepackage{amsfonts}       % blackboard math symbols
\usepackage{nicefrac}       % compact symbols for 1/2, etc.
\usepackage{microtype}      % microtypography
\usepackage{xcolor}         % colors
\usepackage{amssymb,amsmath,yhmath,graphicx,bm,bbm,enumitem,natbib,tikz,stackrel, multirow, makecell}
\usepackage{mathtools}
\usepackage{mathdots}
\usepackage{epsfig}
\usepackage{algorithm}
\usepackage{algpseudocode}
\usetikzlibrary{positioning,matrix,backgrounds,arrows,automata, calc}
\usetikzlibrary{arrows.meta, shapes, fit}
\usepackage{lipsum}
\usepackage{iftex}
\def\boxit#1{\vbox{\hrule\hbox{\vrule\kern6pt
\vbox{\kern6pt#1\kern6pt}\kern6pt\vrule}\hrule}}

\renewcommand{\R}{\mathbb{R}}
\renewcommand{\E}{\mathrm{E}}
\renewcommand{\b }{\mathbf}
\renewcommand{\d}{\mathrm{d}}
\renewcommand{\t}{\text}

\def\wh{\widehat}
\def\wt{\widetilde}

\def\bse{\begin{eqnarray*}}
\def\ese{\end{eqnarray*}}
\def\be{\begin{eqnarray}}
\def\ee{\end{eqnarray}}

\def\boxit#1{\vbox{\hrule\hbox{\vrule\kern6pt
\vbox{\kern6pt#1\kern6pt}\kern6pt\vrule}\hrule}}
\newtheorem{theorem}{Theorem}%[section]
\newtheorem{corollary}{Corollary}%[section]
\newtheorem{assumption}{Assumption}%[section]
\newtheorem{example}{Example}%[section]

\newcommand{\BlackBox}{\rule{1.5ex}{1.5ex}}  % end of proof
\ifdefined\proof
    \renewenvironment{proof}{\par\noindent{\bf Proof\ }}{\hfill\BlackBox\\[2mm]}
\else
    \newenvironment{proof}{\par\noindent{\bf Proof\ }}{\hfill\BlackBox\\[2mm]}
\fi

\def\diag{\hbox{diag}}

\def\dfrac#1#2{{\displaystyle{#1\over#2}}}

\def\boxit#1{\vbox{\hrule\hbox{\vrule\kern6pt
\vbox{\kern6pt#1\kern6pt}\kern6pt\vrule}\hrule}}

\def\cX{{\mathcal{X}}}
\def\cY{{\mathcal{Y}}}
\def\cZ{{\mathcal{Z}}}
\def\cL{{\mathcal{L}}}
\def\cN{{\mathcal{N}}}
\def\cT{{\mathcal{T}}}

\def\cD{{\mathcal{D}}}
\def\cH{{\mathcal{H}}}
\def\cF{{\mathcal{F}}}

\def\tr{{\mathrm{tr}}}
\def\te{{\mathrm{te}}}

\mathtoolsset{showonlyrefs}  

\allowdisplaybreaks % allow equation page break

\title{IWCAE: Importance-Weighted Conditional Autoencoders for Domain-Adaptive Generative Modeling}

\author{Xiaoyi Wen \& Fei Jiang \\ %\thanks{ Use footnote for providing further information about author (webpage, alternative address)---\emph{not} for acknowledging funding agencies.  Funding acknowledgements go at the end of the paper.} \\
Department of Epidemiology and Biostatistics \\
University of California, San Francisco \\
San Francisco, CA 94143, USA \\
\texttt{\{Xiaoyi.Wen,Fei.Jiang\}@ucsf.edu} %\\
}

\begin{document}

\maketitle

\begin{abstract}
Generative models characterize full data distributions and support a broad range of downstream tasks, but their performance may deteriorate when the training and testing distributions differ. Existing domain adaptation methods are often developed under covariate shift or label shift assumptions, which may be restrictive under substantial domain shift. We instead consider a more flexible setting in which there exists a representation under which the conditional response distribution is invariant across domains. We propose an importance-weighted conditional variational autoencoder, termed IWCAE, for transferable conditional distribution learning. IWCAE learns the full conditional response distribution through an importance-weighted conditional likelihood objective while using a maximum mean discrepancy penalty to align the marginal representation distributions across the training and testing domains. This design seeks to preserve predictive information while suppressing domain-specific variation. We further develop a sampling-importance-resampling procedure for approximate predictive sampling when direct sampling from the conditional latent prior is difficult. Theoretically, we establish the asymptotic validity of the proposed sampling procedure. Experiments on three medical datasets demonstrate the effectiveness of IWCAE in improving cross-domain predictive performance and quantifying predictive uncertainty under distribution shift.

\end{abstract}

\section{Introduction}

Generative models have become an important tool for analyzing complex data \citep{kingma2014auto, goodfellow2020generative, papamakarios2021normalizing}. Unlike traditional prediction methods that estimate only the conditional mean, generative models learn the full conditional distribution of the outcome given the predictors. As a result, they can generate realistic samples and provide a complete description of uncertainty in the target variable \citep{kohl2018probabilistic, yu2024structured}. These properties have led to successful applications in many fields, including medical imaging, electronic health records, and computer vision \citep{pu2016variational, kebaili2023deep, qiu2025deep}.

%Most existing generative models assume that the training and testing data are drawn from the same distribution. Under this assumption, the distribution learned from the training data can be directly applied to generate outcomes for new observations. In practice, however, this assumption is often violated \citep{hendrycks2019benchmarking}. The training and testing data may differ because of changes in data collection, measurement procedures, or population characteristics. For example, medical images collected at different hospitals may be acquired using different scanners, resulting in systematic measurement differences. Similarly, clinicians with different levels of experience may record electronic health records differently, leading to variations in clinical documentation. These distribution differences raise an important question: can a generative model trained on one dataset accurately generate the target distribution for another?

Most generative models assume that the training and testing data follow the same distribution, so that a model learned from the training data can be directly applied to new observations. In practice, this assumption is often violated due to differences in data collection, measurement procedures, or population characteristics \citep{hendrycks2019benchmarking}. For example, medical images collected at different hospitals may be acquired using different scanners and clinicians with different levels of experience may record electronic health records differently. These distribution differences raise an important question: can a generative model trained on one dataset accurately generate the target distribution for another?

A substantial body of literature has examined discrepancies between training and test data distributions under the frameworks of covariate shift and label shift.  Under covariate shift, the distribution of the predictors changes across domains, while the conditional distribution of the outcome given the predictors remains the same \citep{shimodaira2000improving, huang2006correcting, sugiyama2007covariate}. Under label shift, the conditional distribution of the predictors given the outcome is assumed to be invariant, whereas the marginal distribution of the outcome may differ across domains \citep{zhang2013domain, garg2020unified}. Building on these assumptions, a variety of domain adaptation methods have been developed, including importance reweighting \citep{shimodaira2000improving,sugiyama2008direct,bickel2009discriminative}, marginal feature alignment \citep{pan2010domain,peng2019moment,xu2025ehm}, and prediction-conditioned alignment \citep{long2018conditional,liu2021adversarial,nguyen2025casual}.

%These approaches have several limitations. Importance reweighting can become statistically unstable when the required density ratio must be estimated in a high-dimensional predictor space, particularly when the training and testing distributions have limited overlap and the resulting importance weights are highly variable. Marginal feature alignment does not, by itself, guarantee equality of the corresponding conditional outcome distributions across domains \citep{gong2016domain,Johansson2019SupportAI}. Prediction-conditioned alignment methods are predominantly designed for classification and may be sensitive to errors in predicted labels or class probabilities. More fundamentally, the respective conditional invariance assumptions underlying covariate shift and label shift can be restrictive and may fail when populations, measurement processes, outcome prevalence, or labeling mechanisms differ across domains \citep{rojas2018invariant,tachet2020domain}.

These approaches have several limitations. Importance reweighting can be unstable in high-dimensional settings with limited distributional overlap between the training and testing domains, while marginal feature alignment does not guarantee conditional invariance across domains \citep{gong2016domain,Johansson2019SupportAI}. Prediction-conditioned methods are mainly developed for classification and can be sensitive to prediction errors. More fundamentally, the invariance assumptions underlying covariate shift and label shift may fail when populations, measurement processes, outcome prevalence, or labeling mechanisms differ across domains \citep{rojas2018invariant,tachet2020domain}.

These limitations motivate a more flexible setting. We assume that there exists a predictor representation that aligns the training and testing distributions while preserving an invariant conditional relationship with the outcome. Rather than imposing invariance in the original input space, this formulation allows the model to learn a representation that satisfies the invariance assumption while retaining outcome-relevant information.

More specifically, we propose an importance-weighted conditional autoencoding framework (IWCAE) that jointly learns a domain-invariant predictor representation and a conditional latent-variable model for the outcome distribution. By incorporating importance weighting, our approach provides a tighter approximation to the marginal log-likelihood than the standard variational autoencoder objective, thereby improving distributional modeling. Meanwhile, joint optimization of representation alignment and conditional distribution estimation balances predictive performance and robustness to distribution shift. To evaluate the proposed framework, we conduct experiments on three medical applications involving heterogeneous data modalities: dementia classification from clinical notes, MRI reconstruction from two-dimensional images, and 4D Flow MRI super-resolution from three-dimensional velocity fields. Across these applications, IWCAE generally achieves better predictive performance than the considered baselines under distribution shift, demonstrating its applicability across different data modalities and outcome types.

Our proposal is related to, but fundamentally distinct from, existing approaches to invariant representation learning \citep{long2015learning,arjovsky2019invariant,li2022invariant,wu2025prominent}. Invariant representation learning aims to learn a representation that is both predictive of the outcome and stable across domains \citep{zhao2022fundamental}. However, existing methods are primarily designed for point prediction by optimizing objectives such as the squared error or cross-entropy loss, rather than modeling the full conditional outcome distribution. Consequently, they do not naturally provide uncertainty quantification for predictions. In contrast, our method directly models the conditional outcome distribution, enabling both robust prediction under distribution shift and principled uncertainty quantification. Our main contributions are summarized as follows.
\begin{itemize}
    \item We introduce IWCAE, a distributional domain-adaptation framework that jointly learns the full conditional response distribution and aligns the represented training and testing marginals. 
    \item We develop an importance-weighted training objective and a sampling-importance-resampling procedure for inference, and establish their asymptotic properties.
    \item Experiments on three medical datasets with heterogeneous data modalities demonstrate the effectiveness of IWCAE for conditional generative prediction under cross-domain distribution shifts.
\end{itemize}

\section{Related Work}\label{sec:related_work}

\textbf{Domain adaptation and invariant representation learning.} Existing domain adaptation methods can be broadly categorized into instance weighting and feature transformation approaches. Instance weighting methods typically rely on the assumption of an invariant conditional distribution and address domain shift by reweighting training-domain samples according to the discrepancy between training and testing input distributions \citep{sugiyama2007covariate,sugiyama2010conditional,sun2011two}. Instead of directly estimating density ratios, iterative reweighting strategies based on AdaBoost have also been explored \citep{dat2007boost,taherkhani2020adaboost, gupta2025boosting}. Feature transformation methods instead seek a domain-invariant representation in which the discrepancy between training and testing domains is reduced \citep{daume2007frustratingly,pan2010domain}. Various distribution discrepancy measures have been adopted for representation alignment, including maximum mean discrepancy (MMD) \citep{pan2010domain,li2018domain,watahiki2025cross,wang2026rethinking}, Kullback-Leibler (KL) divergence \citep{zhuang2015supervised,wang2021respecting, amoukou2026entropic}, and Jensen-Shannon divergence \citep{chen2010location,dey2016information,cheng2026domain}. Optimal transport-based approaches further utilize Wasserstein distances to measure and minimize domain discrepancy \citep{lee2019sliced,zhou2021domain,he2024gradual,kocc2026incorporating}. %Most existing representation-based domain adaptation methods focus on aligning marginal feature distributions between domains. However, recent theoretical and empirical studies have demonstrated that marginal distribution alignment alone may be insufficient for reliable domain transfer \citep{zhao2019learning,tachet2020domain,yang2024cod}. Domain adversarial learning addresses this issue by incorporating adversarial objectives to learn domain-agnostic representations \citep{ganin2016domain,rahman2020correlation,shen2024continual}. Beyond distribution alignment, another line of work seeks invariant representations by exploiting multiple training environments. \citet{arjovsky2019invariant} proposed Invariant Risk Minimization (IRM), which aims to identify representations under which the optimal predictor remains invariant across training environments. Under appropriate assumptions, \citet{koyama2020out} established that the invariant representations which maximize the prediction information can achieve optimal domain generalization.

\textbf{Conditional generative modeling.} Variational autoencoders (VAE) provide a flexible latent variable framework for learning complex data distributions \citep{kingma2014auto,rezende2014stochastic}. Their conditional extensions model the distribution of an outcome given observed covariates and have been widely used for conditional generation and probabilistic prediction \citep{sohn2015learning,kim2021conditional,zhao2024conditional,balik2025bayesian,debes2026distributional}. By sampling from the latent space, conditional VAE can generate multiple plausible predictions and thereby characterize predictive uncertainty. This capability has been exploited in ambiguous tumor segmentation \citep{kohl2018probabilistic,wu2024diversified, li2026gmm}, combined with conformal prediction \citep{yu2024structured,alijani2025wqlcp}, and applied to probabilistic time series forecasting \citep{he2024distributional,wu2025k}. Alternative generative approaches, including GANs, diffusion models, and flow-based models, have also been explored for conditional distribution modeling \citep{goodfellow2020generative,ho2020denoising,lipman2023flow}. However, GANs may suffer from training instability and mode collapse \citep{gulrajani2017improved}, while conventional diffusion models often require iterative sampling \citep{song2023consistency}. Standard conditional VAE, however, do not explicitly account for distribution shifts between the training and testing domains. Existing studies have addressed this limitation by combining conditional VAE with domain adaptation techniques, including marginal representation alignment \citep{wu2021unsupervised,lee2022application,wang2023generalized,saka2025alignad} and domain-adversarial learning \citep{wang2022multi,hassan2025unsupervised}. Although these strategies may improve cross-domain generalization, the role of the latent variable structure in preserving predictive information and facilitating domain adaptation remains insufficiently understood \citep{du2020learning}.

%\section{Notation}

%Suppose $X$ and $Y$ are random variables taking values in $\cX \subseteq \R^p$ and $\cY \subseteq \R^q$, respectively. Let $\cX$ be a measurable space. %For two probability measures $P_X$ and $Q_X$ on $\cX$, the integral probability metric (IPM) associated with a function class $\cF$ is defined as
%\begin{align}
 %   \gamma_{\cF}(P_X, Q_X) := \sup_{f \in \cF} \left| \int_{\cX} f \d P_X - \int_{\cX} f \d Q_X \right| = \sup_{f \in \cF} \left| \E_{X \sim P_X} \left[ f(X) \right] - \E_{X \sim Q_X} \left[ f(X) \right] \right|,
%\end{align}
%where $\cF$ is a class of bounded measurable functions on $\cX$. Let $k : \cX \times \cX \to \R$ be a kernel with associated reproducing kernel Hilbert space (RKHS) $\cH_k$. The $\gamma_{\cF}(P_X, Q_X) $ is called the maximum mean discrepancy (MMD) when $\cF = \{ f: \left\| f \right\|_{\cH_k} \le 1 \}$. Let $P_X$ denote the distribution of $X$, and let $p_X$ denote its density. 

\section{Domain-adaptive conditional generative modeling}

In this section, we formulate domain adaptation for conditional generative modeling and develop an invariant-representation framework for learning the conditional response distribution across domains. We first introduce the notation and data structure used throughout the paper. Let $X \in \cX \subseteq \R^p$ and $Y \in \cY \subseteq \R^q$ denote the predictor and response, respectively. For the training domain, let $P_X^{\tr}$, $P_{Y\mid X}^{\tr}$, and $P_{XY}^{\tr}$ denote the marginal, conditional, and joint distributions, with corresponding densities $p^{\tr}(\b x)$, $p^{\tr}(\b y \mid \b x)$, and $p^{\tr}(\b x,\b y)$. We use $P_X^{\te}$, $P_{Y\mid X}^{\te}$, and $P_{XY}^{\te}$ and their corresponding densities analogously for the testing domain. The observed data consist of labeled training samples $\cD^{\tr} = \left\{ \left(\b x_i^{\tr}, \b y_i^{\tr} \right) \right\}_{i=1}^n$ and unlabeled testing inputs $\cD^{\te} = \{\b x_j^{\te}\}_{j=1}^m$. Following the unsupervised domain adaptation setting, the inputs from tetsing domain are available during training to facilitate distributional alignment, whereas their corresponding responses remain unobserved.

\subsection{Problem formulation}\label{sec:problem_formulation}

Let $\cT$ denote a class of measurable mappings from $\cX \subseteq \R^p$ to $\R^{\tilde{p}}$. Rather than requiring the conditional distribution of $Y$ given the original input $X$ to remain invariant across domains, we assume that there exists a representation $\tau\in\cT$ such that the conditional distribution of $Y$ given $\tau(X)$ is shared by the training and testing domains. This formulation allows domain-specific variation to be removed at the representation level, even when the conditional distributions given the original input differ across domains. We formalize this assumption below.

\begin{assumption}[Conditional invariant representation]\label{assum:invariate_trans}  There exists  $\tau \in \cT$ such that
\begin{align}
    P_{Y \mid \tau(X)}^{\tr} = P_{Y \mid \tau(X)}^{\te} \text{ and } P^{\tr}_{\tau(X)}  = P^{\te}_{\tau(X)}\label{eq:assum_invariant_trans}
\end{align}
\end{assumption}
Assumption~\ref{assum:invariate_trans} is related to invariant representation assumptions commonly used in domain adaptation \citep{pan2010domain,rojas2018invariant,tachet2020domain}. The mapping $\tau(X)$ may represent a low-dimensional transformation of the input or, when $\tau$ is a masking operator, a subset of the original covariates \citep{pan2010domain,long2014transfer,peng2019moment,wu2025prominent}. %Assumption~\ref{assum:invariate_trans} does not require $P^{\tr}_{Y\mid X}=P^{\te}_{Y\mid X}$. However, its conditional invariance requirement recovers this condition when $\tau$ is the identity mapping, and also implies it when $\tau(X)$ is sufficient for predicting $Y$ in both domains. 
Thus, our assumption provides a structural condition under which transfer remains possible even when the classical covariate-shift condition does not hold.

\subsection{Learning transferable representations}\label{sec:learn_representation}
 
We are interested in learning a transformation function $\tau$ that contains as much information as possible about the target $Y$, while at the same time filtering out information related to distribution discrepency between testing and training samples. More specifically, Let $\{P_{\bm{\theta}}(\cdot \mid \tau(\b x)): \tau \in \cT, \bm{\theta} \in \bm{\Theta} \}$ be a parametric family of conditional distributions on $\cY$, indexed by the representation value $\tau(\b x)$. We estimate the conditional model on the training domain by minimizing the logarithmic loss, a population formulation is
\begin{align}
       \left( \bm{\theta}^*, \tau^* \right) = & \argmin_{\bm{\theta} \in \bm{\Theta}, \tau \in \cT} \cL\left( \bm{\theta}, \tau \right) 
       \quad \t{subject to} \quad D \left( P^{\tr}_{\tau(X)}, P^{\te}_{\tau(X)} \right) = 0, \label{eq:population_constrained_rep_learning}
\end{align}
where $\cL\left( \bm{\theta}, \tau \right) := \E_{(X,Y) \sim P^{\tr}_{XY}} \left[- \log p_{\bm{\theta}}(Y \mid \tau(X)) \right]$ denotes the population negative log-likelihood and $D (\cdot, \cdot)$ is a discrepancy between two distributions. 

The optimization of \eqref{eq:population_constrained_rep_learning}   consists of two components: minimizing the logarithmic loss and aligning the marginal distributions of the learned representations. When the conditional likelihood $p_{\bm{\theta}}\left( \b y\mid \tau(\b x) \right)$ has a tractable and differentiable form, it can be optimized directly using gradient-based methods \citep{fu2012conditional, martens2015optimizing}. However, because $\tau(X)$ is a representation of the predictor $X$, it generally preserves only part of the information contained in $X$. %We therefore introduce a latent variable $Z$ to capture the residual information in $X$ that is not encoded by $\tau(X)$. 
We therefore introduce a latent variable $Z$ to capture residual outcome-relevant information not fully explained by $\tau(X)$, which may include information associated with $X$ that are not preserved by the transformation.
Building on this idea, we adopt a conditional latent-variable model \citep{kingma2014auto, sohn2015learning} and propose an importance-weighted conditional autoencoder (IWCAE). The importance-weighted objective provides a tighter approximation to the marginal log-likelihood than the conventional variational autoencoder objective, resulting in a more accurate estimate of the conditional outcome distribution. In addition, we choose $D(\cdot, \cdot)$ to be the maximum mean discrepancy (MMD) \citep{gretton2006kernel}, a kernel-based measure of the discrepancy between probability distributions, to encourage alignment between the learned representation distributions in the training and testing domains.

\subsection{Generative model estimation}\label{sec:estimation}

%\feicomment{Below should follow this order (a) Define $\mathcal{L}$ in (2) (b) Define $D$ in (2); (c) the final loss function (d) algorithm. (f) inference}

This section presents the estimation procedure corresponding to the population objective in \eqref{eq:population_constrained_rep_learning}. It combines importance-weighted variational learning for conditional distribution estimation with marginal representation alignment. 

%\subsubsection{Importance-weighted variational learning}\label{sec:iw_variational_learning}

We first develop a conditional latent variable model for estimating the predictive distribution $P_{\bm{\theta}}( \cdot \mid \tau(\b x))$ appearing in the optimization problem \eqref{eq:population_constrained_rep_learning}. Let $\bm{\theta} = \left( \bm{\theta}_1, \bm{\theta}_2 \right) \in \bm{\Theta}:= \bm{\Theta}_1 \times \bm{\Theta}_2$ and introduce a latent variable $\b z \in \R^d$. We model the conditional density as
\begin{align}
    p_{\bm{\theta}}\left( \b y \mid \tau(\b x) \right) & = \int p_{\bm{\theta}_1}\left( \b y \mid \b z, \tau(\b x) \right) p_{\bm{\theta}_2} \left( \b z \mid \tau(\b x) \right) \d \b z \label{eq:conditional_gen_model}
\end{align}
where $p_{\bm{\theta}_2} \left( \b z \mid \tau(\b x) \right)$ denotes the latent prior conditioned on the learned representation, $p_{\bm{\theta}_1}\left( \b y \mid \b z, \tau(\b x) \right)$ is the conditional decoder. The corresponding posterior density is
\begin{align}
    p_{\bm{\theta}}\left( \b z \mid \tau(\b x), \b y \right) = \frac{p_{\bm{\theta}_1}\left( \b y \mid \b z, \tau(\b x) \right) p_{\bm{\theta}_2} \left( \b z \mid \tau(\b x) \right)}{p_{\bm{\theta}}\left( \b y \mid \tau(\b x) \right)}. \label{eq:true_posterior}
\end{align} 

The marginal likelihood in \eqref{eq:conditional_gen_model} is generally intractable \citep{diederik2019introduction}, and hence so is the posterior in $p_{\bm{\theta}}\left(\b z \mid \tau(\b x), \b y \right)$. We therefore introduce a variational distribution $Q_{\bm{\gamma}}(\cdot \mid \tau(\b x),\b y)$ with density $q_{\bm{\gamma}}(\b z \mid \tau(\b x),\b y)$ where $\bm{\gamma} \in \bm{\Gamma}$. Throughout this paper, we assume that $q_{\bm{\gamma}}$ belongs to a tractable parametric family. 

In this paper, we use the following importance-weighted object to estimate the variational parameter $\bm{\gamma}$:
\begin{align}
    \epsilon_K \left( \bm{\theta}_1, \bm{\theta}_2,  \bm{\gamma}, \tau; \b x, \b y \right) = \E_{\substack{\b z_1,\ldots,\b z_K \sim Q_{\bm\gamma}(\cdot\mid\tau(\b x),\b y)}} \left[ \log \left( \frac{1}{K} \sum_{j=1}^K \frac{p_{\bm{\theta}_1}\left(\b y \mid \b z_{j}, \tau(\b x) \right) p_{\bm{\theta}_2} \left(\b z_{j} \mid \tau(\b x) \right)}{q_{\bm{\gamma}}\left(\b z_{j} \mid \tau(\b x), \b y \right)} \right) \right]. \label{eq:sample_eq1}
\end{align}
The $\epsilon_K$ is a lower bound of the conditional log-likelihood. When $K=1$, the $\epsilon_K$ is equivalent to the evidence lower bound (ELBO) used in VAE models. When $K \to \infty$, \citet[Theorem~1]{burda2016importance} show that this lower bound becomes monotonically tighter as the number of importance samples $K$ increases and converges to the exact log-likelihood for the standard VAE. We establish the analogous result for the conditional VAE setting in Appendix~\ref{sec:additional_theorey}. Consequently, maximizing $\epsilon_K$ is equivalent to maximizing the conditional log-likelihood when $K \to \infty$. Compared with the standard ELBO, the importance-weighted objective therefore provides a tighter approximation to the conditional log-likelihood and may yield a more accurate characterization of the conditional distribution.

We measure the discrepancy between the training and testing representation distributions using the maximum mean discrepancy (MMD). Let $k_{\tau(X)}$ be a bounded kernel on the representation space $\tau(\cX)$, and let $\cH_{k_{\tau(X)}}$ denote its associated reproducing kernel Hilbert space (RKHS). For probability distributions $P_{\tau(X)}^{\tr}$ and $P_{\tau(X)}^{\te}$, the MMD is defined as
\begin{align}
    \t{MMD}_{k_{\tau(X)}} \left( P^{\tr}_{\tau(X)}, P^{\te}_{\tau(X)} \right) = \sup_{f \in \cF} \left| \E_{\tau(X) \sim P^{\tr}_{\tau(X)}} \left[f \left(\tau(X) \right) \right] - \E_{\tau(X) \sim P^{\te}_{\tau(X)}} \left[f \left(\tau(X) \right) \right] \right|, \label{eq:def_mmd_dist}
\end{align}
where $\cF = \{ f: \left\| f \right\|_{\cH_{k_{\tau(X)}}} \le 1 \}$. MMD is an integral probability metric induced by the unit ball of an RKHS \citep{sriperumbudur2012empirical} and is closely related to the energy distance under appropriate choices of kernels \citep{sejdinovic2013equivalence}. Marginal representation alignment based on MMD has been widely adopted in unsupervised domain adaptation \citep{pan2010domain,long2013adaptation,li2018domain}. Then we define  $D \left( P^{\tr}_{\tau(X)}, P^{\te}_{\tau(X)} \right)$ in \eqref{eq:population_constrained_rep_learning} to be $D \left( P^{\tr}_{\tau(X)}, P^{\te}_{\tau(X)} \right) = \t{MMD}^2_{k_{\tau(X)}} \left( P^{\tr}_{\tau(X)}, P^{\te}_{\tau(X)} \right)$. %:
%\begin{align}
 %   D \left( P^{\tr}_{\tau(X)}, P^{\te}_{\tau(X)} \right) = \t{MMD}^2_{k_{\tau(X)}} \left( P^{\tr}_{\tau(X)}, P^{\te}_{\tau(X)} \right). \label{eq:def_div_margin}
%\end{align}
%When plugging the sample version of marginal distributions $\wh{P}^{\tr}_{\tau(X)}, \wh{P}^{\te}_{\tau(X)}$, of $\tau$, an unbiased estimator of the squared MMD is 
%\begin{align}
 %   \t{MMD}^2_{k_{\tau(X)}} \left( \wh{P}^{\tr}_{\tau(X)}, \wh{P}^{\te}_{\tau(X)} \right) & = \frac{1}{n(n-1)} \sum_{i=1}^n \sum_{i'=1}^n k_{\tau(X)} \left( \tau(\b x^{\tr}_i), \tau(\b x^{\tr}_{i'}) \right) \\
 %   & \quad + \frac{1}{m(m-1)} \sum_{j=1}^m \sum_{j'=1}^m k_{\tau(X)} \left( \tau(\b x^{\te}_j), \tau(\b x^{\te}_{j'}) \right) \\
  %  & \quad - \frac{2}{nm} \sum_{i=1}^n \sum_{j=1}^m k_{\tau(X)} \left( \tau(\b x^{\tr}_i), \tau(\b x^{\te}_j) \right). \label{eq:def_emp_mmd_dist}
%\end{align}
Combining this choice with \eqref{eq:sample_eq1},% and \eqref{eq:def_emp_mmd_dist}, 
we define the IWCAE objective function to be defined as
\begin{align}
       & \quad  \left( \wh{\bm{\theta}}_1^{\t{IW}}, \wh{\bm{\theta}}_2^{\t{IW}}, \wh{\bm{\gamma}}^{\t{IW}}, \wh{\tau}^{\t{IW}} \right) \\
        & = \argmin_{ \bm{\theta}_1 \in  \bm{\Theta}_1, \bm{\theta}_2 \in  \bm{\Theta}_2, \bm{\gamma} \in  \bm{\Gamma}, \tau \in \cT}  - \frac{1}{n} \sum_{i=1}^n \epsilon_K \left( \bm{\theta}_1, \bm{\theta}_2,  \bm{\gamma}, \tau; \b x_i, \b y_i \right) + \lambda \t{MMD}^2_{k_{\tau(X)}} \left( \wh{P}^{\tr}_{\tau(X)}, \wh{P}^{\te}_{\tau(X)} \right), \label{eq:sample_eq_n}
\end{align}
where $\lambda$ is a penalty parameter that controls the trade-off between prediction accuracy and domain alignment, $\t{MMD}^2_{k_{\tau(X)}} \left( \wh{P}^{\tr}_{\tau(X)}, \wh{P}^{\te}_{\tau(X)} \right)$ is an unbiased estimator of the squared MMD computed by the sample version of marginal distributions $\wh{P}^{\tr}_{\tau(X)}, \wh{P}^{\te}_{\tau(X)}$.
In the experiments, we adopt the distance-induced kernel associated with the Euclidean metric, whose equivalence to the Euclidean energy distance is established in the Appendix~\ref{sec:supp_representation_class_align}. The Appendix~\ref{sec:implement_detail} describes the distributional specifications of the encoders and decoder, the representation classes and the explicit loss function used in our implementation.

\subsection{Inference}\label{sec:SIR_inference}

We approximate the predictive distribution using the sampling-importance-resampling (SIR) procedure \citep{rubin1987comment}, which is widely used in variational latent variable models \citep{bauer2019resampled,aneja2021contrastive}. We adopt SIR for its flexibility in accommodating conditional prior distributions from which direct sampling may be inconvenient. Notably, direct sampling without SIR is also feasible for the Gaussian conditional priors.

To facilitate sampling, we introduce a proposal encoder $Q_{\bm{\varphi}} \left(\cdot \mid \tau(\b x) \right)$. For an input $\b x_i \in \cX$, Algorithm~\ref{alg:SIR_samping_method} generates $M$ samples $\{\b y_{ij}\}_{j=1}^M$ from $L$ proposal samples. Section~\ref{sec:theoretical_results} shows that, as $L\to\infty$, these samples converge in distribution to draws from $P_{\bm{\theta}}(\cdot\mid\tau(\b x_i))$. The conditional mean is approximated by $\bar{\b y}_i = \frac{1}{M}\sum_{j=1}^M \b y_{ij}$, which converges to $\E_{\bm{\theta}}[Y\mid\tau(X)=\tau(\b x_i)]$ as $L\to\infty$ and subsequently $M \to \infty$.

\noindent
\begin{minipage}[t]{0.48\textwidth}
\vspace{0pt}

Since the distribution of SIR samples $\{\b y_{ij}\}_{j=1}^M$ converge to $P_{\bm{\theta}}(\cdot\mid\tau(\b x_i))$, the proposed sampling procedure can recover the distribution of $Y_i$. We utilize the quantiles of the distribution to quantify the prediction uncertainty.

\textbf{Binary outcome}: Suppose that $y \in \{0, 1\}$. For each input $\b x_i$, let $p_i := P_{\bm{\theta}}\left( Y=1 \mid \tau(X) = \tau(\b x_i) \right)$. For each resampled latent variable $\b z_{iI_j}$ obtained by Algorithm~\ref{alg:SIR_samping_method}, let $p_{ij} = P_{\bm{\theta}_1}\left( Y=1 \mid \tau(\b x_i), \b z_{i I_j} \right)$. Let $\wh{q}_{\frac{\alpha}{2}}\left( \tau(\b x_i) \right)$ and $\wh{q}_{1-\frac{\alpha}{2}}\left( \tau(\b x_i) \right)$ denote the empirical $\alpha/2$ and $(1-\alpha/2)$ quantiles of $\left( p_{ij} \right)_{j=1}^M$, respectively. We define $\wh{C}_{1-\alpha}\left( \tau(\b x_i) \right) := \left[ \wh{q}_{\alpha/2}\left( \tau(\b x_i) \right), \wh{q}_{1-\alpha/2}\left( \tau(\b x_i) \right) \right]$, whose length summarizes the predictive uncertainty in the probability of class $Y=1$ induced by the latent distribution.

\end{minipage}
\hfill
\begin{minipage}[t]{0.48\textwidth}
\vspace{-0.5pt}
\begin{algorithm}[H]
\caption{Sampling--importance--resampling}
\label{alg:SIR_samping_method}
\small
\begin{algorithmic}[1]
\Require Transformed input $\tau(\b x_i)$; proposal
$Q_{\bm{\varphi}}$; conditional prior $P_{\bm{\theta}_2}$;
decoder $P_{\bm{\theta}_1}$; sample sizes $L$ and $M$
\State Draw $\b z_{i1},\ldots,\b z_{iL}
\sim Q_{\bm{\varphi}}(\cdot\mid\tau(\b x_i))$
\For{$l=1,\ldots,L$}
    \State $r_l\gets
    \dfrac{
    p_{\bm{\theta}_2}(\b z_{il}\mid\tau(\b x_i))
    }{
    q_{\bm{\varphi}}(\b z_{il}\mid\tau(\b x_i))
    }$
\EndFor
\State $w_l\gets r_l/\sum_{s=1}^L r_s$ for $l=1,\ldots,L$
\State Draw $I_1,\ldots,I_M
\sim\operatorname{Categorical}(w_1,\ldots,w_L)$
\For{$j=1,\ldots,M$}
    \State Draw $\b y_{ij}\sim
    P_{\bm{\theta}_1}
    (\cdot\mid\tau(\b x_i),\b z_{iI_j})$
\EndFor
\State \Return $\{\b y_{ij}\}_{j=1}^M$
\end{algorithmic}
\end{algorithm}
\end{minipage}

\textbf{Continuous outcome}: Suppose that $y \in \R$. For each input $\b x_i$, let $\left( y_{ij} \right)_{j=1}^M$ be the samples generated by Algorithm~\ref{alg:SIR_samping_method}. Let $\wh{q}_{\frac{\alpha}{2}}\left( \tau(\b x_i) \right)$ and $\wh{q}_{1-\frac{\alpha}{2}}\left( \tau(\b x_i) \right)$ denote the empirical $\alpha/2$ and $(1-\alpha/2)$ quantiles of $\left( y_{ij} \right)_{j=1}^M$, respectively. We define the empirical prediction interval as $\wh{C}_{1-\alpha}\left( \tau(\b x_i) \right) := \left[ \wh{q}_{\alpha/2}\left( \tau(\b x_i) \right), \wh{q}_{1-\alpha/2}\left( \tau(\b x_i) \right) \right]$, whose length summarizes the predictive uncertainty of the continuous outcome. 

For multivariate responses, componentwise prediction intervals may be obtained from the corresponding empirical quantiles of the SIR samples. These intervals provide componentwise measures of predictive uncertainty and are used in the experiments in Section~\ref{sec:real_data_application}. 

In practice, the $\left( \bm{\theta}_1, \bm{\theta}_2, \tau \right)$ in Algorithm~\ref{alg:SIR_samping_method} are replaced by the fitted estimates $\left( \wh{\bm{\theta}}_1^{\t{IW}}, \wh{\bm{\theta}}_2^{\t{IW}}, \wh{\tau}^{\t{IW}} \right)$ obtained from \eqref{eq:sample_eq_n}. The proposal parameter $\wh{\bm{\varphi}}^{\t{IW}}$ is learned by minimizing the KL divergence between the fitted variational distribution $Q_{\wh{\bm{\gamma}}^{\t{IW}}} \left(\cdot \mid \wh{\tau}^{\t{IW}}(\b x), \b y \right)$ and the proposal distribution $Q_{\wh{\bm{\varphi}}^{\t{IW}}} \left(\cdot \mid \wh{\tau}^{\t{IW}}(\b x) \right)$.

\section{Theoretical Analysis}
\label{sec:theoretical_results}

In this section, we establish the asymptotic validity of the proposed SIR procedure by showing that the distribution of the generated samples converges to $P_{\bm{\theta}}\left(\cdot \mid \tau(\b x) \right)$ as the number of samples tends to infinity.
\begin{theorem}[Asymptotic validity of SIR predictive sampling]\label{thm:asym_dist_of_samply_y}
    For any fixed $\b x_i \in \cX$, suppose that the importance ratio $p_{\bm{\theta}_2}\left( \b z \mid \tau(\b x) \right)/q_{\bm{\varphi}}\left( \b z \mid \tau(\b x) \right)$ is uniformly bounded. Let $\left( \b y_{ij} \right)_{j=1}^M$ be the samples generated by Algorithm~\ref{alg:SIR_samping_method}. Then, as $L \to \infty$, $(\b y_{i1},\ldots, \b y_{iM})$ converges in distribution to $(Y_1,\ldots,Y_M)$, where $Y_1,\ldots,Y_M \overset{\mathrm{i.i.d.}}{\sim} P_{\bm{\theta}} (\cdot\mid \tau(\b x_i))$.
\end{theorem}
%\feicomment{Only keep Theorem 5 and Corollary 7 in the main text. Others are auxiliary results. Put into appendix. }

The following corollary is an immediate consequence of Theorem~\ref{thm:asym_dist_of_samply_y} and establishes asymptotically valid prediction intervals for continous univariate responses.
\begin{corollary}[Asymptotic validity of SIR prediction intervals]\label{coro:valid_prediction_inerval}
    Suppose that $\cY \subseteq \R$. For a fixed $\b x_i \in \cX$, let the predictive cumulative distribution function denoted by $F_{\bm{\theta}}\left(y \mid \tau(\b x_i) \right) = P_{\bm{\theta}}\left(Y \le y \mid \tau(X) = \tau(\b x_i) \right)$. Let $\left( y_{ij} \right)_{j=1}^M$ be the samples generated by Algorithm~\ref{alg:SIR_samping_method}, and let $\wh{q}_{\frac{\alpha}{2}}\left( \tau(\b x_i) \right)$ and $\wh{q}_{1-\frac{\alpha}{2}}\left( \tau(\b x_i) \right)$ denote the empirical $\alpha/2$ and $(1-\alpha/2)$ quantiles of $\left( y_{ij} \right)_{j=1}^M$, respectively. Define the empirical prediction interval $\wh{C}_{1-\alpha}\left( \tau(\b x_i) \right) := \left[ \wh{q}_{\alpha/2}\left( \tau(\b x_i) \right), \wh{q}_{1-\alpha/2}\left( \tau(\b x_i) \right) \right]$. Assume that: (i) the importance ratio $\frac{p_{\bm{\theta}_2}\left( \b z \mid \tau(\b x) \right)}{q_{\bm{\varphi}}\left( \b z \mid \tau(\b x) \right)}$ is uniformly bounded, and (ii) $F_{\bm{\theta}}(\cdot \mid \tau(\b x_i))$ is continuous and strictly increasing in neighborhoods of the $\alpha/2$ and $(1-\alpha/2)$ quantiles. Then 
    \begin{align}    
    \lim_{L\to\infty, M \to \infty} P_{\bm{\theta}} \left( Y\in \wh{C}_{1-\alpha}\left( \tau(\b x_i) \right) \mid \tau(X)= \tau(\b x_i) \right) = 1-\alpha.   
    \end{align}
\end{corollary}

Corollary~\ref{coro:valid_prediction_inerval} the validity of uncertainty quantification based on the SIR procedure. This result primarily applies to continuous responses, as it requires $F_{\bm{\theta}}(\cdot \mid \tau(\b x_i))$ to be continuous in neighborhoods of the relevant quantiles. The proofs of the main results are provided in Appendix~\ref{sec:supp_proof}. 

%Appendix~B presents the monotonicity and asymptotic convergence of $\epsilon_K$. %, including the monotonicity and asymptotic convergence of $\epsilon_K$, the limiting entropy characterization and the testing domain generalization error bound.

\section{Real data application}\label{sec:real_data_application}

\begin{figure}%[h!]
    \begin{center}
        \begin{tabular}{c}				    
        \psfig{figure=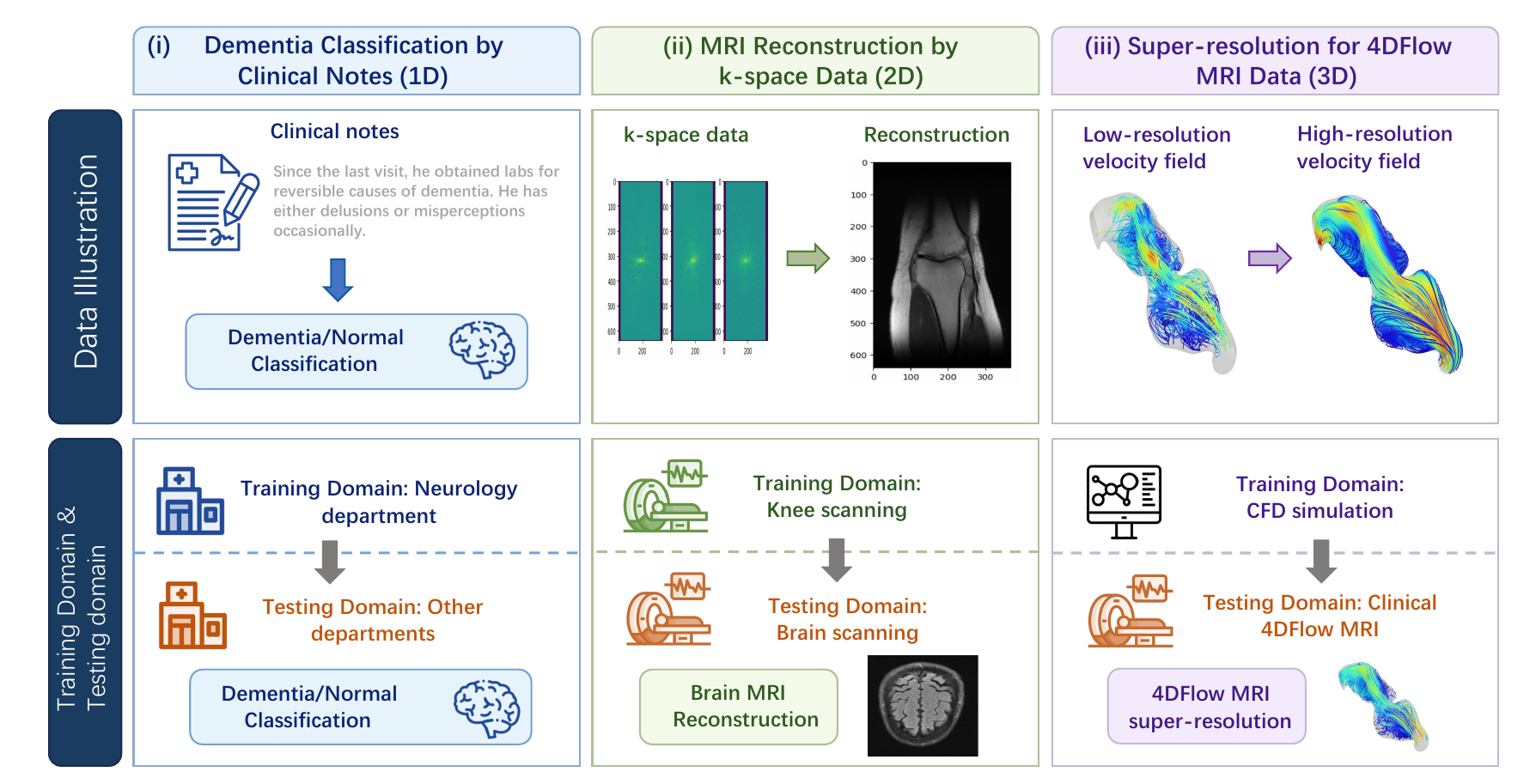,width=0.9\textwidth,angle=0} 

        \end{tabular}
	\end{center}
    
    \caption{Illustration of the datasets in real data analysis and domain-shift settings.}
    \label{fig:real_data_analysis}
\end{figure}

In the real-data experiments, we evaluate the domain generalization capability of the proposed framework on three medical applications: (i) dementia classification from clinical consultation notes, (ii) magnetic resonance imaging (MRI) reconstruction from undersampled k-space measurements, and (iii) 4D Flow MRI super-resolution. These tasks span a diverse range of data modalities, progressing from one-dimensional text data to two-dimensional imaging data and three-dimensional velocity field data. In each application, the training and testing domains differ, requiring the learned representation to preserve predictive information while facilitating cross-domain transfer. An overview of the datasets and domain configurations is provided in Figure~\ref{fig:real_data_analysis}.

\graphicspath{{figs/}}

\subsection{Dementia classification}

%The UCSF dementia dataset comprises 39381 clinical consultation notes collected across Neurology, Geriatric Medicine, Psychiatry, and Primary Care, with substantial cross-department variation in writing style, terminology, and documentation practices. We formulate dementia identification as a binary classification task. The model is trained using clinical notes from the Neurology Department, with corresponding labels indicating the presence or absence of dementia. The in-domain data were split into training and testing sets at an 80:20 ratio, comprising 2280 training notes (757 dementia and 1523 non-dementia) and 571 test notes (189 dementia and 382 non-dementia). The out-of-domain (OOD) test set comprised 918 clinical notes describing neurological symptoms, including 280 dementia cases and 638 non-dementia cases. We consider two out-of-domain settings: OOD1 combines Neurology and non-Neurology notes, whereas OOD2 contains only non-Neurology notes.

The UCSF dementia dataset comprises 39381 clinical notes from Neurology, Geriatric Medicine, Psychiatry, and Primary Care, with substantial variation in documentation practices across departments. For binary dementia classification, Neurology notes were split into training (2280 notes, 757 dementia cases) and in-domain testing (571 notes, 189 dementia cases) sets at an 80:20 ratio. For out-of-domain (OOD) evaluation, we selected 918 notes describing neurological symptoms from the remaining departments, including 280 dementia cases. OOD1 combines Neurology and non-Neurology notes, whereas OOD2 includes only non-Neurology notes.

\begin{figure}%[h!]
    \begin{center}
        \begin{tabular}{c}				    
        \psfig{figure=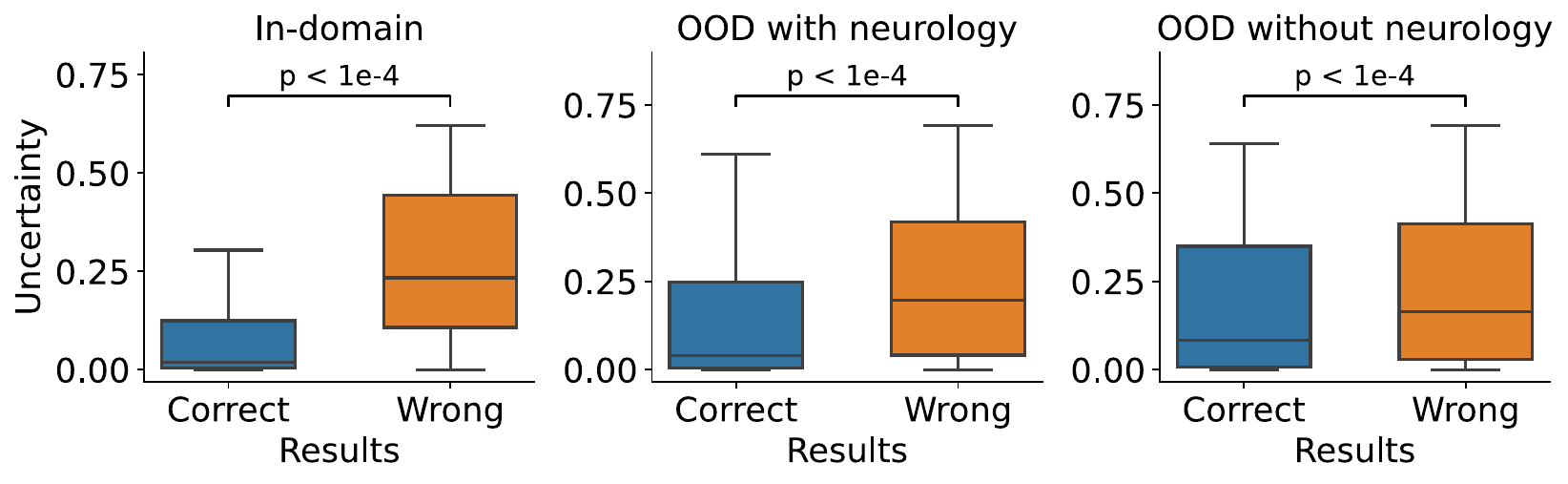,width=0.8\textwidth,angle=0} 

        \end{tabular}
	\end{center}
    
    \caption{Box plots of predictive uncertainty for dementia classification under the in-domain and two out-of-domain evaluation settings. The $p < 1e^{-4}$ indicates correctly classified samples exhibit significantly lower predictive uncertainty than misclassified samples.}
    \label{fig:dementia_binary_uncertainty}
\end{figure}

We generate embeddings from the clinical notes using ClinicalBERT \citep{huang2019clinicalbert}. These embeddings serve as the input to the deep learning models. We compare IWCAE with CNN, domain adversarial neural network (DANN) \citep{ganin2016domain}, margin disparity discrepancy (MDD) \citep{zhang2019bridging}, Engression with CNN backbone (CNN+Eng) \citep{shen2025engression}, and Conditional Variational Autoencoder (CVAE) \citep{sohn2015learning}; the CNN-based methods use the same backbone to ensure a fair comparison. 
Table~\ref{tab:compare_binary_classify_demnetia} reports the classification accuracy across testing domains. IWCAE achieves the best overall performance in both OOD settings. Furthermore, our method quantifies the prediction uncertainty by the width of the 95\% prediction interval obtained from the SIR samples. Figure~\ref{fig:dementia_binary_uncertainty} shows that correctly classified notes consistently exhibit lower uncertainty than misclassified notes across all settings.  The difference between the two groups is most prominent in the test sample without domain shift.  This suggests that lower uncertainty is generally associated with better prediction performance. In practice, uncertainty estimates can therefore be used to assess the reliability of individual predictions. Additional details on preprocessing, model architectures, hyperparameter settings, classification metrics, and ROC curves are provided in Appendix~\ref{sec:supp_real_data_dementia}.

\begin{table}%[h!]
     \caption{Classification accuracy with 95\% exact binomial confidence intervals for dementia classification. Confidence intervals are reported in parentheses.}
    \label{tab:compare_binary_classify_demnetia}
    \centering
    \renewcommand{\arraystretch}{1.15}
    \setlength{\tabcolsep}{3pt}
    \small
    \begin{tabular}{@{}ccccccc@{}}
    \toprule
      & CNN & DANN & MDD & CNN+Eng & CVAE & IWCAE \\
    \midrule
    In-domain & \makecell{0.832 \\ (0.799,0.862)} & \makecell{0.821 \\ (0.787,0.852)} & \makecell{0.832 \\ (0.799,0.862)} & \makecell{0.809 \\ (0.774,0.841)} & \makecell{0.825 \\ (0.792,0.855)} & \makecell{\textbf{0.848} \\(0.816,0.876)} \\
    OOD1  & \makecell{0.731 \\ (0.707, 0.753)} & \makecell{0.698 \\ (0.674,0.721)} & \makecell{0.752 \\ (0.729,0.774)} & \makecell{0.724 \\ (0.700,0.745)} & \makecell{0.737 \\ (0.714,0.759)} & \makecell{\textbf{0.790} \\(0.768,0.810)} \\
    OOD2 & \makecell{0.668 \\ (0.636,0.698)} & \makecell{0.621 \\ (0.589,0.652)} & \makecell{0.703 \\ (0.672,0.732)} & \makecell{0.672 \\(0.639,0.700)} & \makecell{0.682 \\(0.651,0.712)} & \makecell{\textbf{0.753} \\(0.724,0.780)} \\
     \bottomrule
    \end{tabular}
\end{table}

\graphicspath{{figs/}}

%\o{To assess the contributions of individual IWCAE components, we conduct ablation experiments by comparing the full IWCAE framework ($K=5$) with variants that omit selected components. The detailed ablation results are provided in Appendix~\ref{sec:supp_real_data_dementia}.}

\subsection{MRI reconstruction}

We evaluate IWCAE on accelerating MRI reconstruction using the multi-coil FastMRI dataset \citep{zbontar2018fastmri}.  The study includes 1000 knee MRI images for training, 500 knee MRI images for in-domain evaluation, and 500 brain images for out-of-domain evaluation. For each image, 10 receiver coils are retained, the complex-valued k-space data are cropped to $600 \times 320$, and the real and imaginary components are represented as separate channels. We apply a four-fold undersampling mask to the k-space data to generate the model input, while the fully sampled image reconstructed using the inverse Fourier transform serves as the target. The goal is to accelerate MRI acquisition by collecting only a fraction of the k-space data, thereby reducing scan time. The trained model then reconstructs a high-quality image that closely matches the fully sampled MRI. We compare IWCAE with the Variational Network (VN) \citep{hammernik2018learning}, Engression with VN backbone (VN+Eng) \citep{shen2025engression}, CVAE, and CVAE+MMD \citep{lotfollahi2020conditional} on the task of reconstructing fully sampled MRI images.  %All the conditional generative models use the same variational network backbone, with architectural and hyperparameter details provided in the Appendix~A.4.2. 

\begin{figure}%[h!]
    \begin{center}
        \begin{tabular}{c}				    
        \psfig{figure=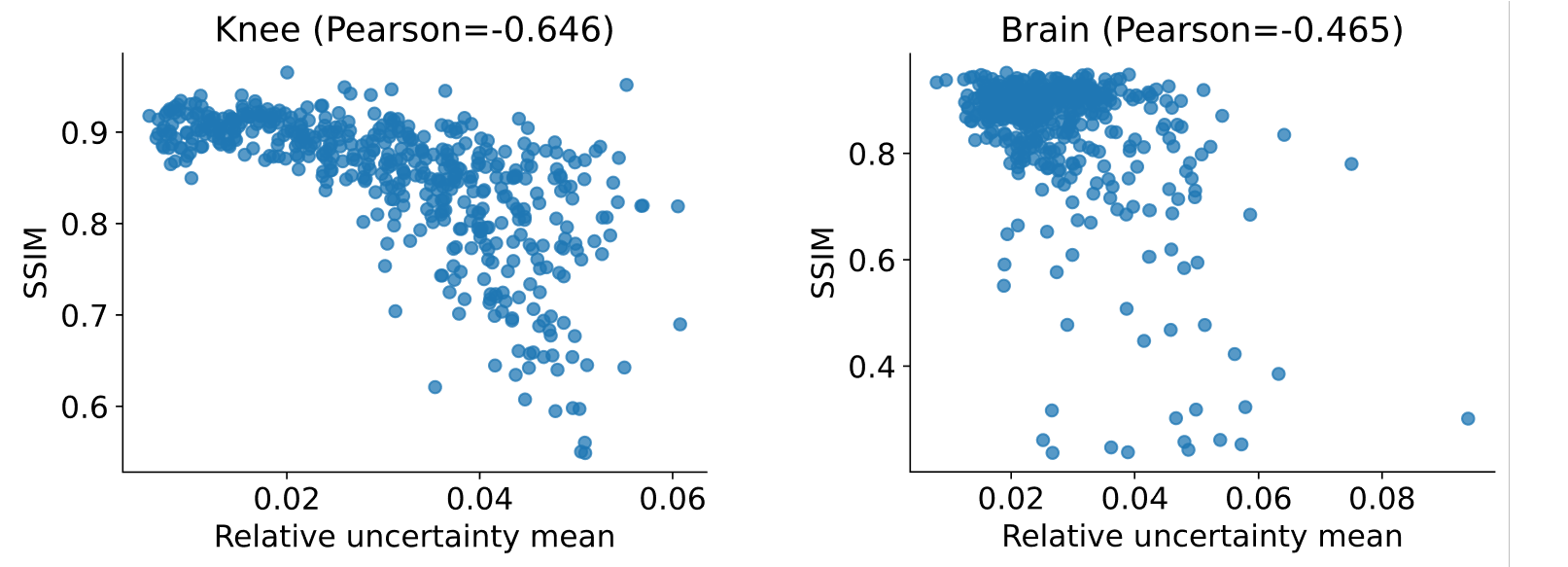,width=0.7\textwidth,angle=0} \\

        \end{tabular}
	\end{center}
    
    \caption{Scatter plots of the mean relative uncertainty versus SSIM for knee and brain MRI. The Pearson correlation coefficient between the two quantities is reported in the title of each panel.
    }
    \label{fig:compare_pred_uncertainty}
\end{figure}

Reconstruction performance is evaluated using normalized mean squared error (NMSE) and structural similarity index measure (SSIM) \citep{wang2003multiscale}. NMSE and SSIM are computed for each test image, and the mean and standard deviation across all knee and brain MRI test images are reported in Table~\ref{tab:compare_MRI_recon}. IWCAE achieves the best overall performance in both the in-domain (knee) and OOD (brain) settings. Using the SIR procedure in Algorithm~\ref{alg:SIR_samping_method}, IWCAE generates multiple reconstruction samples for each input, from which pixelwise 95\% prediction-interval widths and image-level mean relative uncertainty are computed. Figure~\ref{fig:compare_pred_uncertainty} shows a clear negative association between mean relative uncertainty and SSIM in both knee and brain MRI, indicating that the proposed uncertainty measure is informative of reconstruction fidelity and may help assess prediction quality when ground-truth images are unavailable. Additional details on preprocessing, model architectures, hyperparameter settings, uncertainty calculation, and results comparison are provided in Appendix~\ref{sec:supp_real_data_mri}. %\o{We also provide the ablation studies in Appendix~\ref{sec:supp_real_data_mri}.}

\begin{table}%[h!]
     \caption{Comparison of NMSE and SSIM for MRI reconstruction. Values are reported as mean (standard deviation).}
    \label{tab:compare_MRI_recon}
    \centering
    \renewcommand{\arraystretch}{0.7} % default is 1.0
   \begin{tabular}{llccccc}
    \toprule
      & & VN & VN+Eng & CVAE & CVAE+MMD & IWCAE \\
    \midrule
    \multirow{2}{*}{NMSE} & Knee & 0.017(0.007) & 0.018(0.007) & 0.019(0.008) & 0.029(0.024) & \textbf{0.016}(0.006) \\
    & Brain & 0.074(0.063) & 0.077(0.067) & 0.038(0.026) & 0.519(0.130) & \textbf{0.034}(0.022) \\
    \cmidrule(lr){1-7}
    \multirow{2}{*}{SSIM} & Knee & 0.830(0.081) & 0.830(0.081) & 0.827(0.084) & 0.791(0.095) & \textbf{0.849}(0.074) \\
    & Brain & 0.742(0.132) & 0.740(0.135) & 0.827(0.130) & 0.715(0.111) & \textbf{0.848}(0.125) \\
    \bottomrule
    \end{tabular}
\end{table}

\graphicspath{{figs/}}

\subsection{Super-Resolution of 4DFlow MRI data}

%In this section, we consider the super-resolution of 4D Flow MRI (4DF) data. 4D Flow MRI provides in vivo measurements of blood flow dynamics while suffers from low spatial resolution and imaging artifacts. A common strategy to improve the resolution of 4DF data is to learn a mapping from low-resolution to high-resolution flow fields using computational fluid dynamics (CFD) simulations. Specifically, high-resolution CFD data and their downsampled counterparts are used for training, while real 4D Flow MRI data are used for testing, creating a substantial domain shift between simulated and acquired flow fields. The dataset contains nine vascular geometries: seven with CFD data only and two with paired CFD and 4DF data, comprising one normal geometry and one aneurysmal geometry. The preprocessing procedure is followed from \citet{wen2026distributional}. 

4D Flow MRI (4DF) measures blood flow dynamics in vivo but suffers from limited spatial resolution and imaging artifacts. For super-resolution, we train models on paired low- and high-resolution computational fluid dynamics (CFD) simulations and evaluate them on real 4DF data, introducing a substantial domain shift. The dataset comprises seven vascular geometries with CFD data only and two with paired CFD and 4DF data (one normal and one aneurysmal). Preprocessing follows \citet{wen2026distributional}.

\graphicspath{{figs/}}
\begin{figure}[h!]
    \begin{center}
        \begin{tabular}{c}				    
        \psfig{figure=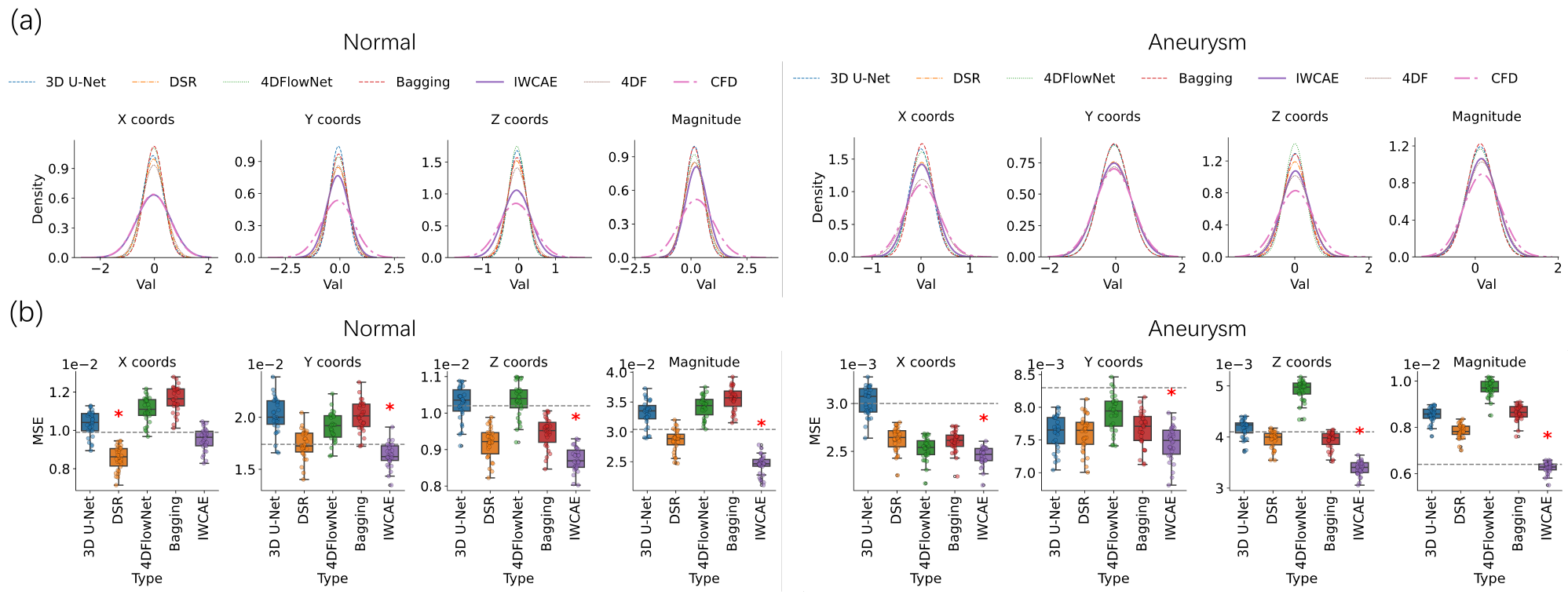,width=0.9\textwidth,angle=0} 

        \end{tabular}
	\end{center}
    
    \caption{Comparison of 3D U-Net, DSR, 4DFlowNet, Bagging and IWCAE on normal and aneurysmal vascular geometries. (a) Estimated velocity distributions produced by each method, compared with the high-resolution CFD reference and the low-resolution 4D Flow MRI measurements. (b) MSE of the reconstructed velocity fields for the five methods. The gray dashed lines indicate the MSE between the low-resolution 4D Flow MRI data and the high-resolution CFD reference. The red star marks the method achieving the lowest mean MSE over 30 independent trials.}
    \label{fig:4df_sr_results}
\end{figure}

We compare proposed IWCAE model with 3D U-Net \citep{cciccek20163d}, distributional super-resolution (DSR) \citep{wen2026distributional}, 4DFlowNet \citep{ferdian20204dflownet}, and Bagging \citep{ericsson2024generalized}. As shown in Figure~\ref{fig:4df_sr_results}(a), our method provides estimated velocity distributions that closely match those obtained from high-resolution CFD simulations in both normal and aneurysmal settings. In addition, Figure~\ref{fig:4df_sr_results}(b) shows that IWCAE achieves the lowest MSE across all three velocity components and velocity magnitude for both normal and aneurysmal geometries, demonstrating improved robustness to the domain shift from CFD to 4D Flow MRI.  Note that, we do not provide uncertainty analysis results because all the data are patches extracted from two 4DF test sample, the uncertainty measures on two samples do not offer clinicial meaning intepretation. Additional details on preprocessing, model architectures and hyperparameter settings are provided in Appendix~\ref{sec:supp_real_data_4df}. %\o{We also provide the ablation studies in Appendix~\ref{sec:supp_real_data_4df}.}

\subsection{Ablation Studies}

To investigate the contributions of the individual components of IWCAE, we conduct additional ablation experiments by comparing the full IWCAE framework ($K=5$) with three variants: (i) a vanilla CVAE without importance weighting or representation alignment, which is also included as a baseline in Table~\ref{tab:compare_binary_classify_demnetia} and Table~\ref{tab:compare_MRI_recon}; (ii) IWCAE with $K=1$, which reduces the importance-weighted objective to the standard ELBO while retaining representation alignment; and (iii) IWCAE with $K=5$ but without representation alignment. The results are presented in Table~\ref{tab:ablation_all_tasks}. It can be seen that the full IWCAE has better OOD performance for all three tasks, highlighting the effects of importance weighting and representation alignment under domain shift.

\begin{table*}[t]
\centering
\caption{
Ablation study across three application tasks. Higher values indicate better performance for Accuracy and SSIM, whereas lower values indicate better performance for NMSE and MSE. Dementia classification results are reported as accuracy (95\% confidence interval width). MRI reconstruction and 4D Flow MRI results are reported as mean (standard deviation), and 4D Flow MRI MSE values are scaled by $10^{-2}$.
}
\label{tab:ablation_all_tasks}
\renewcommand{\arraystretch}{0.85}
\setlength{\tabcolsep}{3pt}
\begin{tabular}{lllcccc}
\toprule
\multirow{2}{*}{Task} &
\multirow{2}{*}{Metric} &
\multirow{2}{*}{Setting} &
\multirow{2}{*}{CVAE} &
\multicolumn{3}{c}{IWCAE} \\
\cmidrule(lr){5-7}
& & & & $K=1$ & No alignment & Full \\
\midrule

% Dementia classification
%\multirow{3}{*}{Dementia}
\multirow{3}{*}{\makecell{Dementia \\ classification}}
& \multirow{3}{*}{Accuracy}
& In-domain & 0.825(0.064) & \textbf{0.849}(0.060) & 0.832(0.063) & 0.848(0.061) \\
& & OOD1 & 0.737(0.045) & 0.770(0.043) & 0.737(0.045) & \textbf{0.790}(0.042) \\
& & OOD2 & 0.682(0.061) & 0.719(0.059) & 0.677(0.062) & \textbf{0.753}(0.057) \\

\midrule

% MRI reconstruction
%\multirow{4}{*}{MRI}
\multirow{4}{*}{\makecell{MRI \\ reconstruction}}
& \multirow{2}{*}{NMSE}
& Knee  & 0.019(0.008) & 0.017(0.006) & \textbf{0.015}(0.007) & 0.016(0.006) \\
& & Brain & 0.038(0.026) & 0.059(0.027) & 0.034(0.028) & \textbf{0.034}(0.022) \\
\cmidrule(lr){2-7}
& \multirow{2}{*}{SSIM}
& Knee  & 0.827(0.084) & 0.843(0.073) & \textbf{0.851}(0.078) & 0.849(0.074) \\
& & Brain & 0.827(0.130) & 0.833(0.127) & 0.841(0.127) & \textbf{0.848}(0.125) \\

\midrule

% 4D Flow MRI
\multirow{8}{*}{\makecell{4DF \\ super-resolution}}
& \multirow{2}{*}{MSE-X}
& Normal   & 1.229(0.200) & \textbf{0.910}(0.062) & 1.967(0.090) & 0.953(0.058) \\
& & Aneurysm & 0.323(0.011) & 0.368(0.016) & 0.967(0.017) & \textbf{0.245}(0.010) \\
\cmidrule(lr){2-7}
& \multirow{2}{*}{MSE-Y}
& Normal   & 2.660(0.428) & 2.024(0.131) & 2.830(0.218) & \textbf{1.636}(0.113) \\
& & Aneurysm & 0.936(0.034) & 0.984(0.035) & 0.941(0.031) & \textbf{0.745}(0.027) \\
\cmidrule(lr){2-7}
& \multirow{2}{*}{MSE-Z}
& Normal   & 1.151(0.141) & 0.991(0.042) & 1.172(0.050) & \textbf{0.873}(0.033) \\
& & Aneurysm & 0.709(0.031) & 0.611(0.026) & 0.615(0.028) & \textbf{0.339}(0.014) \\
\cmidrule(lr){2-7}
& \multirow{2}{*}{MSE-Mag}
& Normal   & 4.268(0.557) & 2.712(0.174) & 4.689(0.282) & \textbf{2.448}(0.162) \\
& & Aneurysm & 1.293(0.052) & 1.063(0.046) & 0.965(0.045) & \textbf{0.626}(0.025) \\

\bottomrule
\end{tabular}
\end{table*}

\section{Conclusion}

In this work, we propose an importance-weighted conditional variational autoencoder (IWCAE) that combines distributional learning with marginal representation alignment for unsupervised domain adaptation. Theoretically, %we show that, as the number of importance samples $K\to\infty$, maximizing the IWCAE objective is equivalent to maximizing the conditional log-likelihood. 
we establish the asymptotic validity of the proposed resampling-based inference procedure. Experiments on three medical datasets demonstrate that IWCAE consistently outperforms existing methods under distribution shift, highlighting its effectiveness and broad applicability.

\subsection*{AI use statement}

%(This section is \textbf{required} and does not count toward the page limit.)

%In this work, we used generative AI tools for [tasks with required disclosure]. We have not used generative AI tools for [other tasks with required disclosure], and [the rest of the required disclosure tasks] are not applicable to this work. Additionally, we used generative AI tools for [tasks with recommended disclosure]. We have reviewed all AI-assisted work. [Elaborate. For example, “we checked LLM-generated research ideas for potential plagiarism through a manual literature survey”, “LLM-generated code was verified and tested for correctness by 2 authors”, etc.]. We take responsibility for the final content of this work, including text, claims or artifacts produced with the aid of generative AI.

In this work, we used generative AI tools to assist with language editing, grammatical corrections, and improving the clarity and readability of the manuscript. We did not use generative AI tools to generate experimental datasets, develop the proposed model, or establish mathematical results and proofs. Other tasks requiring disclosure were not applicable to this work. All AI-assisted suggestions were critically reviewed by the authors, and the final manuscript content was independently verified. We take full responsibility for the final content of this work, including any text, claims, or artifacts produced with the assistance of generative AI.

%\subsection*{Ethics statement}

%(This section is \textbf{recommended} and does not count toward the page limit.)

%If authors feel that their paper submission raises questions regarding the Code of Ethics, they are encouraged to include a paragraph of Ethics Statement (at the end of the main text before references) to address potential concerns where appropriate. Topics include, but are not limited to, studies that involve human subjects, practices to data set releases, potentially harmful insights, methodologies and applications, potential conflicts of interest and sponsorship, discrimination/bias/fairness concerns, privacy and security issues, legal compliance, and research integrity issues (e.g., IRB, documentation, research ethics). This statement should not be more than 1 page.

\subsection*{Reproducibility statement}

%(This section is \textbf{recommended} and does not count toward the page limit.)

All implementation code and data are publicly available at
\url{https://github.com/wenxy123/IWCAE}.
Additional implementation details, including hyperparameter settings and technical proofs, are provided in the Appendix.

%It is important that the work published in ICLR is reproducible. Authors are strongly encouraged to include a paragraph-long Reproducibility Statement at the end of the main text (before references) to discuss the efforts that have been made to ensure reproducibility. This paragraph should not itself describe details needed for reproducing the results, but rather reference the parts of the main paper, appendix, and supplemental materials that will help with reproducibility. For example, for novel models or algorithms, a link to an anonymous downloadable source code can be submitted as supplementary materials; for theoretical results, clear explanations of any assumptions and a complete proof of the claims can be included in the appendix; for any datasets used in the experiments, a complete description of the data processing steps can be provided in the supplementary materials. Each of the above are examples of things that can be referenced in the reproducibility statement.

\bibliography{iclr2027_conference}
\bibliographystyle{iclr2027_conference}

\newpage 

\appendix

%\section{Appendix}

\begin{center}

{\large\bf Appendix}

\end{center}

The appendix is organized into two parts. Section~\ref{sec:implement_detail} provides implementation details for the proposed algorithm. Section~\ref{sec:additional_theorey} presents additional theoretical results, including the asymptotic properties of the IWCAE objective and prediction risk guarantees for the training and testing domains. Section~\ref{sec:supp_proof} presents the proof of the results in main text.% and Section~\ref{sec:supp_aux_lemmas} gives auxiliary lemmas used in the theoretical analysis and proof.

\section{Implementation details}\label{sec:implement_detail}

This section provides implementation details for the proposed IWCAE method. Section~\ref{sec:supp_representation_class_align} discusses the kernel choice for marginal representation alignment. Section~\ref{sec:vae_model} describes the training procedure for the conditional VAE, including the specification of the initial distributions, the training sequence, and the prespecified model architecture. Section~\ref{sec:supp_real_data} provides additional details on the real data experiments.

\subsection{Representation alignment}\label{sec:supp_representation_class_align}

%In this section, we describe the representation classes and alignment procedure used in our framework. A common approach in domain adaptation is to map the input into an RKHS $\cH_k$ associated with a prespecified kernel $k$ \citep{pan2010domain,long2013adaptation,wang2017balanced}. In our framework, we instead parameterize the representation mapping directly and learn it jointly with the conditional distribution model. The following examples illustrate possible choices of $\cT$.

%\begin{example}[Linear representation mapping]\label{exp:tau_linear}
 %   Let 
  %  \begin{align}
   %      \cT = \left\{ \tau_{\b A, \b b}(\b x) = \b A \b x + \b b: \b A \in \R^{\tilde{p} \times p}, \b b \in \R^{\tilde{p}} \right\}
   % \end{align}
   % be the class of linear representation mapping from $\R^p$ to $\R^{\tilde{p}}$.
%\end{example}

%\begin{example}[Two-layer CNN representation mapping]\label{exp:tau_cnn}
 %   Let 
  %  \begin{align}
   %     \cT = \left\{ \tau_{\bm{\omega}}(\b x) = \b W_1 \sigma \left( \b W_0 \b x + \b b_0 \right) + \b b_1: \bm{\omega}=(\b W_0, \b W_1, \b b_0, \b b_1) \in \bm{\Omega} \right\}
  %  \end{align}
   % be the class of two-layer convolutional neural network (CNN) representation mappings from $\R^p$ to $\R^{\tilde p}$, where $\b W_0$ and $\b W_1$ are convolutional operators, $\b b_0$ and $\b b_1$ are bias terms, and $\sigma$ is the ReLU activation function.
%\end{example}

%Linear representation mappings are natural for vector-valued inputs, whereas convolutional mappings are suitable for data with spatial structure, including images and three-dimensional vector fields.

In this section, we describe the representation 
alignment procedure used in our framework. In the marginal representation alignment, we adopt a distance-induced kernel of the form
\begin{align}
    k(\b x, \b x') = \frac{1}{2} \left[ \rho(\b x, \b x_0) + \rho(\b x', \b x_0) - \rho(\b x, \b x') \right]
\end{align}
for $\b x, \b x', \b x_0 \in \cX$ and $\rho$ is a semimetric of negative type on $\cX$ \citep[Definition~13]{sejdinovic2013equivalence}. For such kernels, the squared MMD is equivalent to the energy distance: $2 \t{MMD}^2_{k_{\tau(X)}} \left(P^{\te}_{\tau(X)}, P^{\tr}_{\tau(X)} \right) = \t{ED}\left(P^{\te}_{\tau(X)}, P^{\tr}_{\tau(X)} \right) $ \citep[Theorem~22]{sejdinovic2013equivalence}, where $\t{ED}\left(P^{\te}_{\tau(X)}, P^{\tr}_{\tau(X)} \right)$ denotes the energy distance between the transformed marginal distributions. 

In our implementation, we use the Euclidean distance, yielding 
\begin{align}
    k_{\tau(X)} \left(\tau(\b x), \tau(\b x') \right) = \frac{1}{2} \left( \left\| \tau(\b x) \right\|_2 + \left\| \tau(\b x') \right\|_2 - \left\| \tau(\b x) - \tau(\b x')\right\|_2 \right).
\end{align}
Then we have
\begin{align}
    & \quad 2 \t{MMD}^2_{k_{\tau(X)}} \left(\wh{P}^{\te}_{\tau(X)}, \wh{P}^{\tr}_{\tau(X)} \right) = \t{ED}_{n,m}\left( \wh{P}^{\tr}_{\tau(X)}, \wh{P}^{\te}_{\tau(X)} \right) \\
    & =  \frac{2}{nm} \sum_{i=1}^n \sum_{j=1}^m \left\| \tau(\b x^{\tr}_i) - \tau(\b x^{\te}_j) \right\|_2 - \frac{1}{n(n-1)} \sum_{i=1}^n \sum_{j=1}^n \left\| \tau(\b x^{\tr}_i) - \tau(\b x^{\tr}_j) \right\|_2 \\
    & \quad - \frac{1}{m(m-1)} \sum_{i=1}^m \sum_{j=1}^m \left\| \tau(\b x^{\te}_i) - \tau(\b x^{\te}_j) \right\|_2, \label{eq:sample_ed}
\end{align}
This form provides a direct way to compute the empirical MMD through the energy distance. Moreover, unlike Gaussian or Laplacian kernels, the distance-induced kernel does not require selecting a bandwidth parameter.

\subsection{Variational model for continuous responses}\label{sec:vae_model}

The conditional decoder $p_{\bm{\theta}_1}\left(\b y \mid \b z, \tau(\b x) \right)$ maps the latent variable $\b z$ and the representation $\tau(\b x)$ to the response $\b y$. We assume
\begin{align}
    p_{\bm{\theta}_1}\left(\b y \mid \b z, \tau(\b x) \right) = \cN \big( \b y; \mu_{\bm{\theta}_1}\left( \tau(\b x),\b z \right),\sigma^2 \b I \big). \label{eq:dist_cond_y}
\end{align}
The decoder architecture is flexible and can incorporate a variety of backbone networks, including CNNs, ResNets, and 3D U-Nets. These backbones are typically designed to map $\tau(\b x)$ directly to $\b y$ and therefore require modification to incorporate the latent variable $\b z$. Since $\b z$ is usually low-dimensional and does not share the same structure as $\tau(\b x)$, a common strategy is to project $\b z$ into the dimension of an intermediate feature map and fuse the projected latent representation with the backbone features.

The conditional prior $p_{\bm{\theta}_2}\left( \b z \mid \tau(\b x) \right)$ is also assumed to be a Gaussian distribution
\begin{align}
p_{\bm{\theta}_2}\left( \b z \mid \tau(\b x) \right) = \cN \big( \b z; \mu_{\bm{\theta}_2}\left( \tau(\b x) \right), \diag\left[ \sigma^2_{\bm{\theta}_2}\left( \tau(\b x) \right) \right] \big). \label{eq:dist_cond_z_on_x}
\end{align}
This extends the standard latent-variable model by allowing the prior to adapt to each input. In the non-conditional setting, the prior is typically chosen as a fixed distribution $p(\b z)$, such as the standard Gaussian $\cN(\bm{0},\b I)$. 

The variational posterior density is given by
\begin{align}
q_{\bm{\gamma}}\left(\b z \mid \tau(\b x),\b y \right) = \cN \big(\b z;
\mu_{\bm{\gamma}}\left( \tau(\b x),\b y \right), \diag \left[\sigma^2_{\bm{\gamma}}\left( \tau(\b x),\b y \right)  \right]\big). \label{eq:dist_cond_z_on_xy}
\end{align}

After specifying the encoder and decoder distributions, we summarize the computation of the training loss. Suppose the training data $\{(\b x_i,\b y_i)\}_{i=1}^n$ are partitioned into $M$ mini-batches. For each mini-batch, the training procedure proceeds as follows:

\begin{enumerate}
    \item For $m = 1, \ldots, M$, sample a mini-batch $\left\{ (\b x_i, \b y_i) \right\}_{i=1}^{n_m}$.
    \item Transform the inputs using $\tau$, yielding $\{(\tau(\b x_i),\b y_i)\}_{i=1}^{n_m}$.
    \item For $i = 1,\ldots, n_m$:
    \begin{enumerate}
        \item Use the posterior encoder network to compute $\mu_{\bm\gamma}\left( \tau(\b x_i),\b y_i \right)$, $\sigma_{\bm\gamma}\left( \tau(\b x_i),\b y_i \right)$, and sample $\b z_{i1},\ldots,\b z_{ik}$ via the reparameterization trick: 
        \begin{align*}
            \b z_{ij} = \mu_{\bm{\gamma}}\left( \tau(\b x_i),\b y_i \right) + \sigma_{\bm{\gamma}}\left( \tau(\b x_i),\b y_i \right) \odot \bm{\epsilon}_{ij}, \qquad \bm{\epsilon}_{ij}\sim \cN(\bm{0},\b I),
        \end{align*}
        where $\bm{\epsilon}_{ij} \in \R^d$ denotes the auxiliary variable and $\odot$ means the element-wise multiplications. Under such reparameterization trick we have
        \begin{align*}
            \log \left[ q_{\bm{\gamma}}\left(\b z_{ij} \mid \tau(\b x_i),\b y_i \right) \right] = -\frac{1}{2} \left[
            \left\| \bm{\epsilon}_{ij} \right\|_2^2 + \sum_{\l=1}^d \log \sigma_{il}^2 + d\log (2\pi) \right],
        \end{align*}
        where $\sigma_{il}$ denotes the $l$-th element of $\sigma^2_{\bm{\gamma}}\left( \tau(\b x_i),\b y_i \right) \in \R^d$.
        
        \item Use the conditional prior network to compute $\mu_{\bm\theta_2} \left( \tau(\b x_i) \right)$, $\sigma_{\bm\theta_2} \left( \tau(\b x_i) \right)$ and evaluate $p_{\bm{\theta}_2} \left(\b z_{ij} \mid \tau(\b x_i) \right)$. Specifically, according to \eqref{eq:dist_cond_z_on_x}, the logarithm of the Gaussian density for $p_{\bm{\theta}_2} \left(\b z_{ij} \mid \tau(\b x_i) \right)$ can be written as
        \begin{align*}
            \log \left[ p_{\bm{\theta}_2} \left(\b z_{ij} \mid \tau(\b x_i) \right) \right] = -\frac{1}{2} \left[ \left\| \frac{\b z_{ij} - \mu_{\bm\theta_2} \left( \tau(\b x_i) \right)}{\sigma_{\bm{\theta}_2}\left( \tau(\b x_i) \right)} \right\|_2^2 + \sum_{l=1}^d \log \left( \tilde{\sigma}^2_{il} \right) + d \log(2 \pi) \right],
        \end{align*}
        where $\tilde{\sigma}^2_{il}$ enotes the $l$-th element of $\sigma^2_{\bm{\theta}_2}\left( \tau(\b x_i) \right) \in \R^d$. 
        
        \item Use the decoder network to evaluate $p_{\bm{\theta}_1}\left(\b y_i \mid \b z_{ij}, \tau(\b x_i) \right)$. Specifically, according to \eqref{eq:dist_cond_y}, the logarithm of the Gaussian density for $p_{\bm{\theta}_1}\left(\b y_i \mid \b z_{ij}, \tau(\b x_i) \right)$ can be written as
        \begin{align*}
            \log \left[ p_{\bm{\theta}_1}\left(\b y_i \mid \b z_{ij}, \tau(\b x_i) \right) \right] = -\frac{1}{2\sigma^2} \left\| \b y_i -\mu_{\bm{\theta}_1}\left( \tau(\b x_i),\b z_{ij} \right) \right\|_2^2 -\frac{q}{2} \log(2\pi\sigma^2),
        \end{align*}
        which reduces to MSE loss.
    \end{enumerate}
    \item Define the log importance weight 
    \begin{align}
        \log \left( w_{ij} \right) := \log \left[ p_{\bm{\theta}_1}\left(\b y_i \mid \b z_{ij}, \tau(\b x_i) \right) \right] + \log \left[ p_{\bm{\theta}_2}\left(\b z_{ij} \mid \tau(\b x_i) \right) \right] - \log \left[ q_{\bm{\gamma}}(\b z_{ij} \mid \tau(\b x_i),\b y_i) \right].
    \end{align}
    Then the loss at batch $m$ can be computed as
    \begin{align}
        - \frac{1}{n_m} \sum_{i=1}^{n_m} \left( \log \left\{ \sum_{j=1}^k \exp \left[ \log( w_{ij}) \right] \right\} - \log (k) \right) + \lambda \t{MMD}^2_{k_{\tau(X)}} \left(\wh{P}^{\te}_{\tau(X)}, \wh{P}^{\tr}_{\tau(X)} \right)
    \end{align}
    and then update parameters $(\bm{\theta},\bm{\gamma})$ by gradient descent.
\end{enumerate}

For the second encoder $q_{\bm{\varphi}} \left(\b z \mid \tau(\b x) \right) = \Psi \left(\b z \mid f_{\bm{\varphi}} \left[ \tau(\b x) \right] \right)$, we also assume
\begin{align}
    q_{\bm{\varphi}}\left( \b z \mid \tau(\b x) \right) = \cN \left( \b z; \mu_{\bm{\varphi}}\left( \tau(\b x) \right), \diag \left[ \sigma^2_{\bm{\varphi}}\left( \tau(\b x) \right) \right] \right), \label{eq:dist_cond_z_on_x_stage2}
\end{align}
which approximates the training-time posterior encoder $q_{\bm{\gamma}}(\b z \mid \tau(\b x),\b y)$. Then the loss function for the second stage training is 
\begin{align}
    \cL_2(\bm{\varphi}) = \sum_{i=1}^n D_{\mathrm{KL}} \left(
    Q_{\bm{\gamma}}(\cdot \mid \tau(\b x_i), \b y_i) \parallel Q_{\bm{\varphi}}\left( \cdot \mid \tau(\b x_i) \right) \right), \label{eq:loss2_encoder_kl_div}
\end{align}
which trains the encoder $q_{\bm{\varphi}}\left(\b z \mid \tau(\b x) \right)$ ony based on $\tau(\b x)$ to mimic the training-time posterior encoder $q_{\bm{\gamma}}(\b z \mid \tau(\b x), \b y)$. The \eqref{eq:loss2_encoder_kl_div} can be estimated by the Monte Carlo method as follows
\begin{align*}
    & \sum_{i=1}^n \frac{1}{N} \sum_{j=1}^N \log \left(
    \frac{q_{\bm{\gamma}}(\b z_{ij} \mid \tau(\b x_i), \b y_i)}{ q_{\bm{\varphi}}\left(\b z_{ij} \mid \tau(\b x_i) \right) } \right), & \b z_{ij} \sim Q_{\bm{\gamma}}(\cdot \mid \tau(\b x_i), \b y_i).
\end{align*}

\subsection{Real data analysis}\label{sec:supp_real_data}

In this section, we provide additional details on the three real-data applications. Specifically, Section~\ref{sec:supp_real_data_dementia} describes dementia classification using electronic health records, Section~\ref{sec:supp_real_data_mri} presents MRI reconstruction, and Section~\ref{sec:supp_real_data_4df} details super-resolution of 4D Flow MRI data.

\subsubsection{Dementia classification}\label{sec:supp_real_data_dementia}

In the dementia classification task, we encode each clinical note using ClinicalBERT, obtaining token-level representations in $\R^{512 \times 768}$. We mean-pool these representations over all non-padding tokens and normalize the resulting 768-dimensional note embedding. For each test note from a non-neurology department, we compute its cosine similarity to every note in the neurology reference set and define its source-similarity score as the mean of its ten highest similarity values. We then retain the top 10\% of non-neurology test notes according to this score to construct the OOD evaluation set.

In the construction of IWCAE, each input $\b X$ represents a sequence of contextualized token embeddings. Because an unrestricted perturbation of $\b X$ may substantially alter its semantic content, we restrict the representation mapping $\tau$ to remain close to the identity mapping. To this end, we employ the following residual adapter. The $\tau(\b X)$ has same dimension of $\b X$.
\begin{example}[Residual adapter representation mapping]
    Let $\b X=(\b x_1,\ldots,\b x_L)^\top \in \R^{L \times p}$ denote a sequence of $L$ token embeddings, where $\b x_l \in \R^p$ denotes the length of embedding. In our case we have $L=512$ and $p=768$. Consider the adapter
    \begin{align}
        a_{\bm{\omega}}(\b x) = \b W_1 \mathcal{D}_{\rho} \left( \sigma \left(\b W_0\b x+\b b_0\right) \right) +\b b_1,
    \end{align}
    where
    \begin{align}
        \bm{\omega} = (\b W_0,\b W_1,\b b_0,\b b_1) \in\bm{\Omega}, \qquad \b W_0\in\R^{r\times p}, \quad \b W_1\in\R^{p\times r}, \quad \b b_0\in\R^r, \quad \b b_1\in\R^p.
    \end{align}
    Here, $r$ is the bottleneck dimension, $\sigma$ is the GELU activation function, and $\mathcal{D}_{\rho}$ denotes dropout with rate $\rho$. The class of residual adapter representation mappings is
    \begin{align}
        \cT = \left\{ \tau_{\bm{\omega}}(\b X) = \left( \b x_l + \alpha a_{\bm{\omega}}(\b x_l) \right)_{l=1}^{L} : \bm{\omega}\in\bm{\Omega} \right\},
    \end{align}
    where $\alpha>0$ controls the magnitude of the adapter-induced perturbation. Thus, $\tau_{\bm{\omega}}$ maps
    $\R^{L\times p}$ to $\R^{L\times p}$ while preserving the original representation through the residual connection. In our implementation, we select $\alpha=0.005$, $r=64$ and $\rho=0.1$ for the above residual adapter. 
\end{example}

We compare the proposed IWCAE framework with the following classification methods:
\begin{enumerate}
    \item \textbf{CNN}: the base predictor is a convolutional neural network (CNN) classifier. The ClinicalBERT embedding sequence is processed by a one-dimensional convolutional layer, followed by dropout with rate 0.2 and a fully connected classification layer.
    \item \textbf{DANN}: the domain adversarial neural network (DANN) \citep{ganin2016domain} with the same CNN backbone.
    \item \textbf{MDD}: the margin disparity discrepancy (MDD) \citep{zhang2019bridging} with the same CNN backbone.
    \item \textbf{CNN+Eng}: the Engression model \citep{shen2025engression} is implemented with the same CNN backbone and denoted by CNN+Eng.
    \item \textbf{CVAE}: the conditional variational autoencoder (CVAE) of \citet{sohn2015learning} is used as generative baselines, The conditional decoder is parameterized using the same CNN backbone as the base classifier.
    \item \textbf{IWCAE}: the conditional decoder is parameterized using the same CNN architecture to ensure a fair comparison across methods.
\end{enumerate}

Next we provides the structure of encoders and decoder for the IWCAE. The backbone model is the convolutional neural network (CNN) classifier, where the embedding sequence is processed by a one-dimensional convolutional layer, followed by dropout with rate 0.2 and a fully connected classification layer. For the decoder $p_{\bm{\theta}_1}\left(y \mid \tau(\b X), \b z \right)$, we select $\b z \in \R^{16}$, which means the dimension of latent variable is $d=16$. Then the latent variable $\b z$ is incorportaed to CNN by being projected to the token-embedding dimension $\R^{512 \times 768}$ and concatenated with each transformed token embedding. The conditional prior encoder $p_{\bm{\theta}_2}(\b z \mid \tau(\b X))$ consists of attention pooling over the transformed token embeddings, followed by a linear layer with ReLU activation and two parallel linear mappings that parameterize the mean and log-variance of a diagonal Gaussian distribution over $\b z$. The posterior encoder $q_{\bm{\gamma}}(\b z \mid \tau(\b X), y)$ has the same overall architecture as the prior encoder $p_{\bm{\theta}_2}(\b z \mid \tau(\b X))$, except that it takes the concatenation of the attention-pooled token representation and a learned embedding of the label $y$ as input. The inference decoder $q_{\bm{\varphi}}(\b z \mid \tau(\b X))$ has the same architecture as the prior encoder $p_{\bm{\theta}_2}(\b z \mid \tau(\b X))$. 

During training, we set the number of importance samples to $K=5$ and the regularization coefficient to $\lambda=0.01$. We use the AdamW optimizer with a learning rate of $10^{-4}$ and no weight decay. Except for hyperparameters specific to IWCAE, all remaining hyperparameters are held fixed across the five models to ensure a fair comparison. Each model is trained for 50 epochs. The SIR procedure set $L=128$ and $M=64$.

\begin{figure}%[h!]
    \begin{center}
        \begin{tabular}{c}				    
        \psfig{figure=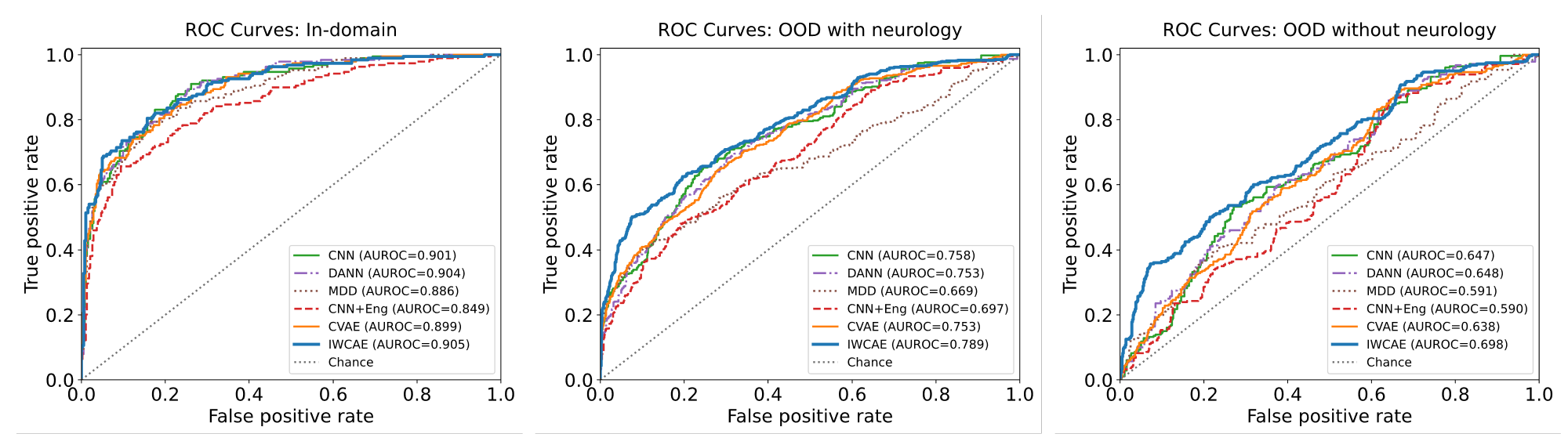,width=1.0\textwidth,angle=0} 

        \end{tabular}
	\end{center}
    
    \caption{ROC curves for dementia classification in the in-domain setting and two out-of-domain settings.}
    \label{fig:dementia_binary_roc}
\end{figure}

The classification performance of all methods under the different evaluation metrics is summarized in Table~\ref{sup_tab:compare_binary_classify_demnetia}, while the corresponding ROC curves are presented in Figure~\ref{fig:dementia_binary_roc}. The comparison of metrics for IWCAE under different importance sampling $K$ are summarized in Table~\ref{tab:compare_K_demnetia}. The comparison of model complexity and computational costs are shown at Table~\ref{tab:compare_demnetia_time}.

For this dementia classification task, we additionally evaluate predictive uncertainty through the empirical coverage of model-based binary prediction sets. Recall that, for each input
$\b x_i$, the model produces latent-conditioned class probabilities $p_{ij} = P_{\bm{\theta}_1}\left( Y=1 \mid \tau(\b x_i), \b z_{i I_j} \right)$ where $\b z_{iI_j}$ denotes the $j$th resampled latent variable. The aggregated predictive probability is approximated by $\hat p_i = \frac{1}{M}\sum_{j=1}^M p_{ij}$.
For a nominal coverage level of $1-\alpha$, with
$\alpha \in (0,1/2)$, we construct the binary label prediction set as follows:
\begin{align}
    \hat{\Gamma}_{1-\alpha}(\mathbf x_i)= \begin{cases}
 \{ 0 \}, & \hat{p}_i \le \alpha, \\
 \{ 1 \}, & \hat{p}_i \ge 1 - \alpha, \\
 \{0,1\}, & \text{Otherwise.}
\end{cases}
\end{align}
For $n$ test observations with ground-truth labels
$y_1,\ldots,y_n$, empirical coverage is calculated as $\frac{1}{n} \sum_{i=1}^n \bm{1}_{I_i} (y_i)$ where $I_i = \hat{\Gamma}_{1-\alpha}(\mathbf x_i)$. The average prediction-set size is computed as
$n^{-1}\sum_{i=1}^n
\left| \hat{\Gamma}_{1-\alpha}(\b x_i) \right|$. 
At the nominal 95\% coverage level ($\alpha=0.05$), the empirical coverage rates for the in-domain, OOD1, and OOD2 datasets are 0.963, 0.919, and 0.894,
respectively. These results demonstrate near-nominal empirical coverage in the in-domain setting, while coverage decreases under distribution shift. Therefore, nominal coverage under a distribution shift remains challenging since it relies on the accuracy of the learned invariant representation and the estimated target-domain conditional distribution. We further emphasize that these binary label prediction sets differ from the probability intervals introduced in Section~3.4. The latter summarize the variation in conditional distribution given the latent variable and provide a subject-level measure of uncertainty. They are not prediction sets
for the observed binary outcome, and their interval lengths quantify a different aspect of predictive uncertainty.

\begin{table}%[h!]
     \caption{Comparison of metrics for IWCAE under different importance sampling $K$.}
    \label{tab:compare_K_demnetia}
    \centering
    \renewcommand{\arraystretch}{0.7} % default is 1.0
   \begin{tabular}{lllllll}
    \toprule
      & & $K=1$ & $K=3$ & $K=5$ & $K=7$ & $K=10$ \\
    \midrule
    \multirow{3}{*}{Accuracy} & In-domain & 0.849 & 0.837 & 0.848 & 0.860 & 0.851 \\
    & OOD1  & 0.770 & 0.783 & 0.790 & 0.780 & 0.754 \\
    & OOD2 & 0.719 & 0.747 & 0.753 & 0.732 & 0.695 \\
     \bottomrule
    \end{tabular}
    \end{table}

\begin{table}%[h!]
     \caption{Comparison of metrics for dementia binary classification.}
    \label{sup_tab:compare_binary_classify_demnetia}
    \centering
    \renewcommand{\arraystretch}{0.7} % default is 1.0
   \begin{tabular}{llllllll}
    \toprule
      & & CNN & DANN & MDD & CNN+Eng & CVAE & IWCAE \\
    \midrule
    \multirow{3}{*}{Accuracy} & In-domain & 0.832 & 0.821 & 0.832 & 0.809 & 0.825 & \textbf{0.848} \\
    & OOD1  & 0.731 & 0.698 & 0.752 & 0.724 & 0.737 & \textbf{0.790} \\
    & OOD2 & 0.668 & 0.621 & 0.703 & 0.672 & 0.682 & \textbf{0.753} \\
    \cmidrule(lr){1-8}
    \multirow{3}{*}{AUROC} & In-domain & 0.901 & 0.904 & 0.886 & 0.849 & 0.899 & \textbf{0.905} \\
    & OOD1 & 0.758 & 0.753 & 0.669 & 0.697 & 0.753 & \textbf{0.789}\\
    & OOD2 & 0.647 & 0.648 & 0.591 & 0.590 & 0.638 & \textbf{0.698} \\
    \cmidrule(lr){1-8}
    \multirow{3}{*}{AUPRC} & In-domain & 0.834 & 0.834 & 0.818 & 0.770 & 0.840 & \textbf{0.849} \\
    & OOD1 & 0.634 & 0.617 & 0.588 & 0.557 & 0.634 & \textbf{0.693} \\
    & OOD2 & 0.419 & 0.434 & 0.420 & 0.372 & 0.423 & \textbf{0.542} \\
    \cmidrule(lr){1-8}
    \multirow{3}{*}{Recall} & In-domain & 0.714 & \textbf{0.788} & 0.587 & 0.561 & 0.683 & 0.704 \\
    & OOD1 & 0.433 & \textbf{0.629} & 0.256 & 0.365 & 0.422 & 0.493 \\
    & OOD2 & 0.243 & \textbf{0.521} & 0.032 & 0.236 & 0.246 & 0.350 \\
    \cmidrule(lr){1-8}
    \multirow{3}{*}{Specificity} & In-domain & 0.890 & 0.838 & \textbf{0.953} & 0.932 & 0.895 & 0.919 \\
    & OOD1 & 0.868 & 0.729 & \textbf{0.980} & 0.889 & 0.881 & 0.926 \\
    & OOD2 & 0.854 & 0.665 & \textbf{0.997} & 0.864 & 0.873 & 0.929 \\
    \cmidrule(lr){1-8}
    \multirow{3}{*}{Precision} & In-domain & 0.763 & 0.706 & \textbf{0.860} & 0.803 & 0.763 & 0.811 \\
    & OOD1 & 0.601 & 0.517 & \textbf{0.857} & 0.602 & 0.621 & 0.755 \\
    & OOD2 & 0.422 & 0.406 & \textbf{0.818} & 0.431  & 0.460 & 0.685 \\
    \cmidrule(lr){1-8}
    \multirow{3}{*}{F1} & In-domain & 0.738 & 0.745 & 0.698 & 0.660 & 0.721 & \textbf{0.754} \\
    & OOD1 & 0.503 & 0.567 & 0.394 & 0.454 & 0.503 & \textbf{0.596} \\
    & OOD2 & 0.308 & 0.456 & 0.062 & 0.305 & 0.321 & \textbf{0.463} \\
    \bottomrule
    \end{tabular}
\end{table}

\graphicspath{{figs/}}

\begin{table}%[h!]
     \caption{Comparison of model complexity and computational costs for dementia classification. Training time is reported in seconds per epoch, while inference time is the total number of seconds across the three evaluation settings.}
    \label{tab:compare_demnetia_time}
    \centering
    \renewcommand{\arraystretch}{1.15}
    \setlength{\tabcolsep}{3pt}
    %\small
    \begin{tabular}{@{}ccccccc@{}}
    \toprule
      & CNN & DANN & MDD & CNN+Eng & CVAE & IWCAE \\
    \midrule
    Parameter count & 147,650 & 151,940 & 147,780 & 147,650 & 516,131 & 616,803 \\
    Training compute & 1.15 & 2.51 & 2.05 & 1.52 & 1.76 & 3.12 \\
    Inference cost & 0.53 & 0.49 & 0.54 & 7.39 & 5.82 & 6.99 \\
     \bottomrule
    \end{tabular}
    \end{table}

\subsubsection{MRI reconstruction}\label{sec:supp_real_data_mri}

In this experiment, we focus on multi-coil knee and brain MRI scans, using knee MRI as the training domain and brain MRI as the testing domain. For each slice, the raw k-space data are represented as a complex-valued tensor of shape $(C,H,W)$, where $C$ denotes the number of receiver coils. We retain 10 coils and crop the k-space measurements to a spatial resolution of $600 \times 320$. Since neural networks typically operate on real-valued inputs, the real and imaginary components are separated and treated as two channels, resulting in an input tensor of shape $(10,600,320,2)$. To simulate accelerated MRI acquisition, a four-fold undersampling mask is applied to the fully sampled k-space data. The resulting undersampled k-space measurements serve as the model input. The reconstruction target is the fully sampled MRI image obtained from the original k-space data through inverse Fourier transformation, with spatial resolution $600 \times 320$.

For the representation mapping in MRI reconstruction, we consider a linear mapping that operates on the multi-coil $k$-space representation through a coil and spatially dependent gate. The same real-valued gate is shared by the real and imaginary components at each coil and $k$-space location. Given an input $k$-space tensor $\b X \in \R^{10 \times 600 \times 320 \times 2}$, the mapping $\tau$ preserves its dimensionality and produces $\tau(\b X) \in \R^{10 \times 600 \times 320 \times 2}$ as follows.
%\begin{example}[Linear representation mapping]\label{exp:tau_linear}
 %   Let 
  %  \begin{align}
  %       \cT = \left\{ \tau_{\b A, \b b}(\b x) = \b A \b x + \b b: \b A \in \R^{\tilde{p} \times p}, \b b \in \R^{\tilde{p}} \right\}
  %  \end{align}
  %  be the class of linear representation mapping from $\R^p$ to $\R^{\tilde{p}}$.
%\end{example}
\begin{example}[Linear representation mapping]\label{exp:tau_linear}
    Let $\b X \in \R^{C \times H \times W \times 2}$ denote a multi-coil k-space representation, where $C$ is the number of coils, $H$ and $W$ denote the spatial dimensions of k-space, and the last dimension contains the real and imaginary components. In our implementation,
    $C=10$, $H=600$, and $W=320$. We consider a coil and spatially dependent multiplicative mapping. Let $\b B \in \R^{C\times H_0\times W_0}$ denote a learnable low-resolution gating parameter, and define $\b G_{\b B} := f_{H,W} \left( \b 1 + \alpha \tanh(\b B) \right) \in \R^{C\times H\times W}$, where $f_{H,W}$ denotes bilinear interpolation to spatial resolution $H \times W$, $\tanh(\cdot)$ denotes the hyperbolic tangent function and $\alpha>0$ controls the magnitude of the representation perturbation. The class of representation mappings is
    \begin{align}
        \cT = \left\{ \tau_{\b B}(\b X): \left[\tau_{\b B}(\b X)\right]_{c,h,w,d} = \left[\b G_{\b B}\right]_{c,h,w} \b X_{c,h,w,d}, \quad \b B \in \bm{\Omega} \right\},
    \end{align}
    for $c=1,\ldots,C$, $h=1,\ldots,H$, $w=1,\ldots,W$, and
    $d\in\{1,2\}$. Thus, the same real-valued gate is applied to the real and imaginary components at each coil and k-space location. For any fixed $\b B$, $\tau_{\b B}$ is a linear mapping from $\R^{C\times H\times W\times 2}$ to $\R^{C\times H\times W\times 2}$ and preserves the original k-space dimensionality. In our implementation, we use $H_0=60$, $W_0=32$, and $\alpha=0.1$.
\end{example}

We compare the proposed IWCAE framework with the following MRI reconstruction methods:
\begin{enumerate}
    \item \textbf{VN}: the variational network (VN) of \citet{hammernik2018learning}.
    \item \textbf{VN+Eng}: the variational network combined with the Engression framework \citep{shen2025engression}.
    \item \textbf{CVAE}: a CVAE whose base model for the conditional decoder is variational network.
    \item \textbf{CVAE+MMD}: a CVAE augmented with a MMD regularization term on the reconstructed image \citep{lotfollahi2020conditional}.
    \item \textbf{IWCAE}: the proposed IWCAE, where the base model for the conditional decoder is variational network.
\end{enumerate}
To ensure a fair comparison, all CVAE-based methods and the proposed IWCAE employ the same variational network backbone for image reconstruction.

\begin{figure}[h!]
    \begin{center}
        \begin{tabular}{c}				            \psfig{figure=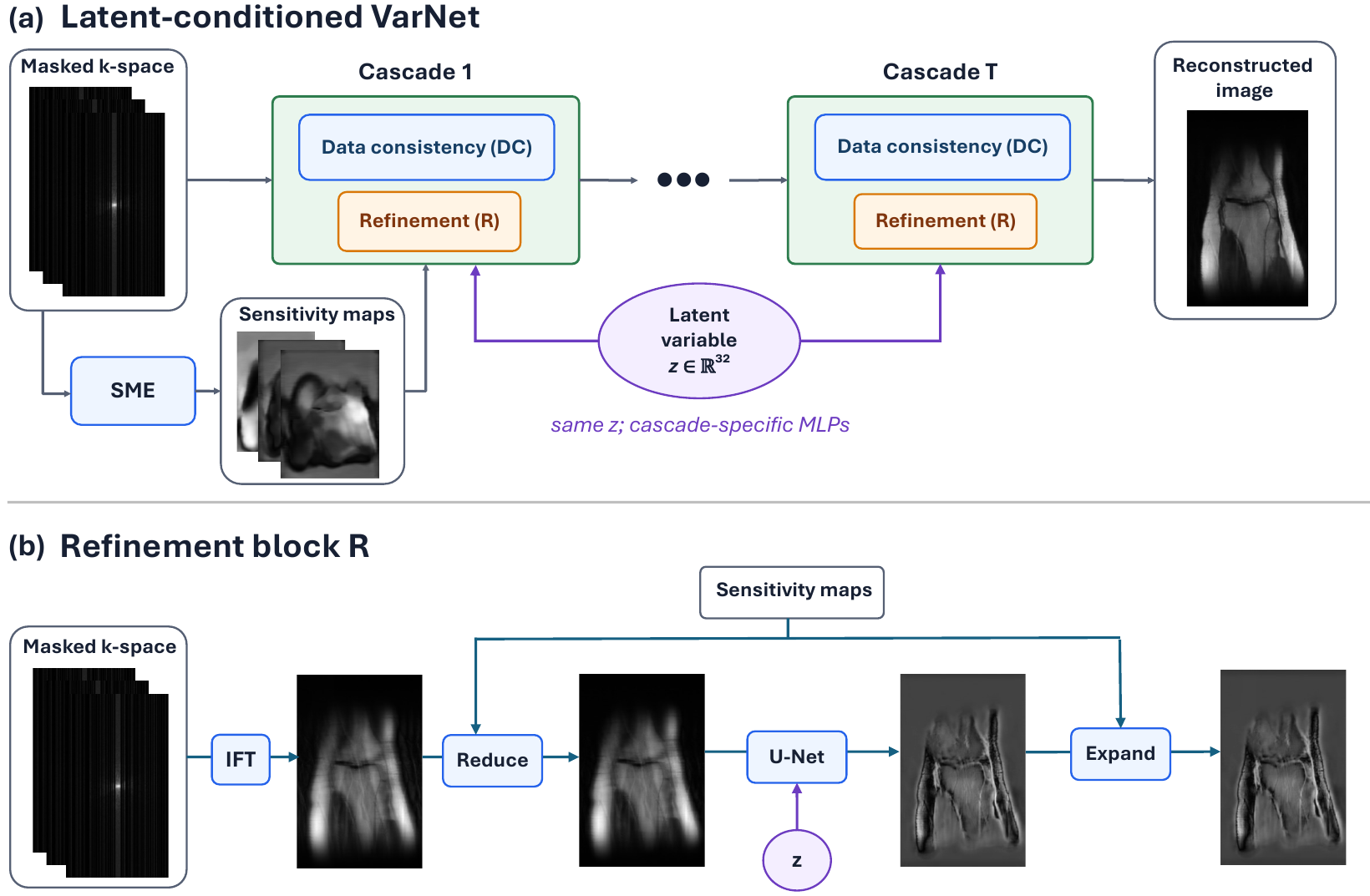,width=0.9\textwidth,angle=0} 
        \end{tabular}
	\end{center}    
    \caption{Illustration of incorporating the latent variable $\b z$ into VarNet. SME denotes sensitivity map estimation, and IFT denotes the inverse Fourier transform.}
    \label{fig:varnet_with_z}
\end{figure}

For the decoder $p_{\bm{\theta}_1} \left(\b Y \mid \tau(\b X), \b z \right)$, we use a variational network (VarNet) backbone and set the latent dimension to $d=32$, so that $\b z \in \R^{32}$. We found empirically that directly injecting the real-valued latent variable into the complex-valued $k$-space input can destabilize training, particularly because perturbations to the measured $k$-space, including the autocalibration signal lines, may distort coil-sensitivity estimation and interfere with the data-consistency operation. We therefore condition only the learned image-domain regularizer within each VarNet cascade on $\b z$ through transformations, while leaving the measured $k$-space data, coil-sensitivity estimation, and data-consistency term unchanged. Figure~\ref{fig:varnet_with_z} illustrates this latent-conditioning mechanism. The resulting latent-conditioned VarNet parameterizes $p_{\bm{\theta}_1} \left(\b Y \mid \tau(\b X), \b z \right)$. In all experiments, we use $T=2$ VarNet cascades. 

The conditional prior encoder $p_{\bm{\theta}_2}(\b z \mid \tau(\b X))$ is a three-layer CNN that processes the real and imaginary components of the masked multi-coil $k$-space, and uses two linear heads to parameterize the mean and log-variance of a 32-dimensional diagonal Gaussian latent distribution. The posterior encoder $q_{\bm{\gamma}}(\b z \mid \tau(\b X), \b Y)$ has the same three-layer CNN structure as the prior encoder but adopts a dual-branch architecture to separately encode the masked $k$-space and target image before concatenating their feature representations. The inference decoder $q_{\bm{\varphi}}(\b z \mid \tau(\b X))$ has the same architecture as the prior encoder $p_{\bm{\theta}_2}(\b z \mid \tau(\b X))$. 

We train each model for 100 epochs using the Adam optimizer with a learning rate of $10^{-4}$ and zero weight decay. For IWCAE, we use $K=5$ importance samples and set the regularization coefficient to $\lambda=1000$. To ensure a fair comparison, all hyperparameters not specific to IWCAE are kept identical across the five models. The SIR procedure set $L=128$ and $M=64$.

\graphicspath{{figs/}}

Based on the SIR inference procedure, the proposed IWCAE framework generates $M$ reconstruction samples $\left( \wh{\b Y}_{ij} \right)_{j=1}^M$ for each undersampled k-space input $\b X_i$, where each sample $\wh{\b Y}_{ij}$ is a reconstructed image of size $600 \times 320$. Let $\wh{y}_{ijml}$ denote the pixel value at location $(m,l)$ in the $j$-th reconstruction sample for subject $i$. For a prescribed significance level $\alpha \in(0,1)$, we define the pixelwise uncertainty width as $w_{iml} = \wh{q}_{iml,1-\frac{\alpha}{2}} - \wh{q}_{iml,\frac{\alpha}{2}}$, where $\wh{q}_{iml,1-\frac{\alpha}{2}}$ and $\wh{q}_{iml,\frac{\alpha}{2}}$ are the empirical $1-\frac{\alpha}{2}$ and $\frac{\alpha}{2}$ quantiles of $\left( \wh{y}_{ijml} \right)_{j=1}^M$. The pixelwise relative uncertainty is computed as $\wt{w}_{iml} = w_{iml}/ \bar{y}_{iml}$, where $\bar{y}_{iml} = \frac{1}{M} \sum_{j=1}^M \wh{y}_{ijml}$. The relative uncertainty mean of an image is defined as $\frac{1}{600 \times 320} \sum_{m=1}^{600} \sum_{l=1}^{320} \wt{w}_{iml}$.

\begin{figure}%[h!]
    \begin{center}
        \begin{tabular}{c}				    
        \psfig{figure=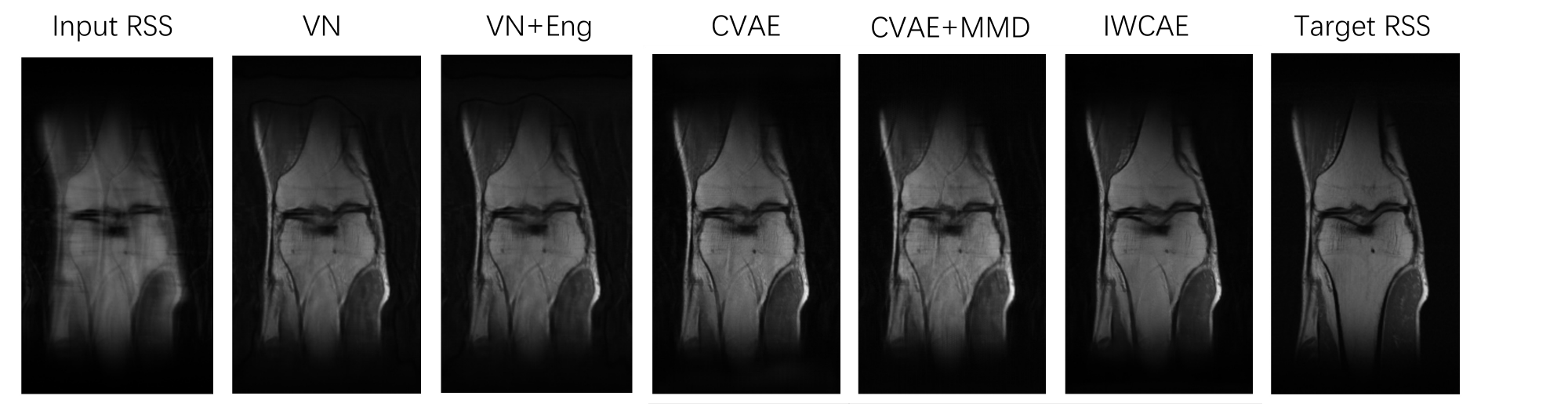,width=1.0\textwidth,angle=0} \\
        (a) Reconstruction for Knee MRI.  \\
        \psfig{figure=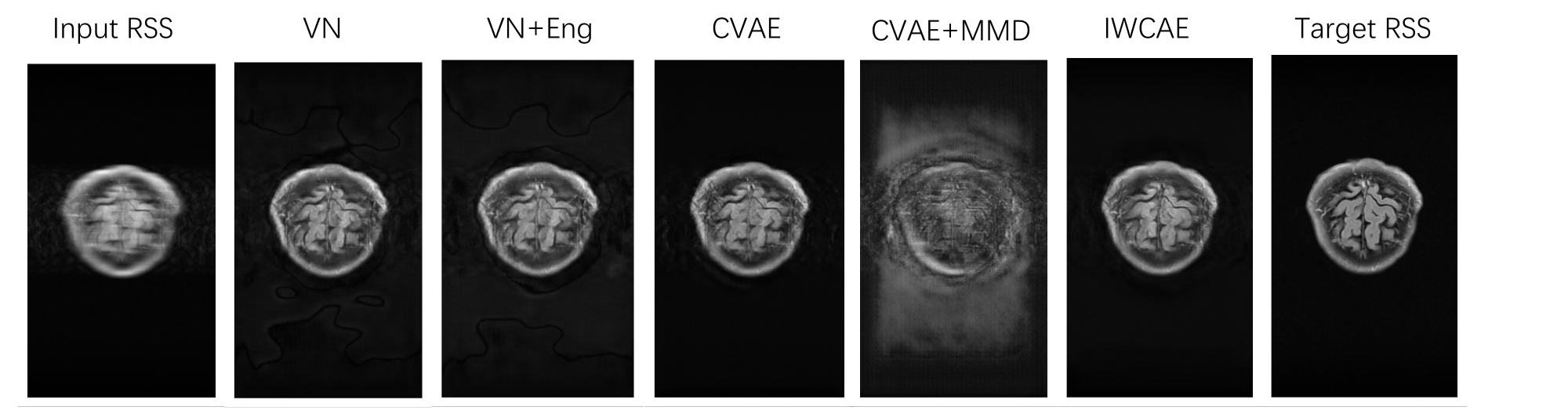,width=1.0\textwidth,angle=0} \\
        (b) Reconstruction for Brain MRI. \\

        \end{tabular}
	\end{center}
    
    \caption{Reconstruction results for selected MRI slices obtained by different methods.}
    \label{fig:compare_models_recon}
\end{figure}

Representative reconstruction results for a selected knee MRI slice and a selected brain MRI slice are presented in Figure~\ref{fig:compare_models_recon}. Consistent with the quantitative results, IWCAE produces reconstructions with higher visual fidelity and fewer artifacts than the competing methods. Notably, the performance of CVAE+MMD deteriorates substantially under the OOD setting. This observation suggests that aligning marginal feature distributions alone may be insufficient for robust cross-domain transfer when the conditional distributions differ across domains. The result is consistent with the motivation underlying Assumption~\ref{assum:invariate_trans}, which seeks a representation $\tau(\b X)$ satisfying conditional invariance in the transformed space rather than relying on the stronger assumption $P^{\tr}(\b Y \mid \b X)=P^{\te}(\b Y \mid \b X)$.

\graphicspath{{figs/}}

%\o{We conduct ablation experiments by comparing the full IWCAE framework ($K=5$) with three variants: (i) a vanilla CVAE without importance weighting or representation alignment, which is also included as a baseline in Table~\ref{tab:compare_MRI_recon}; (ii) IWCAE with $K=1$, which reduces the importance-weighted objective to the standard ELBO while retaining representation alignment; and (iii) IWCAE with $K=5$ but without representation alignment. The results are presented in Table~\ref{tab:compare_MRI_recon_ablation}.}

We also compared the model complexity and computational costs in Table~\ref{tab:compare_mri_time}.
\begin{table}%[h!]
     \caption{Comparison of model complexity and computational costs for MRI reconstruction. Training time is reported in seconds per epoch, while inference time is reported in seconds per image.}
    \label{tab:compare_mri_time}
    \centering
    \renewcommand{\arraystretch}{1.15}
    \setlength{\tabcolsep}{3pt}
    %\small
    \begin{tabular}{@{}cccccc@{}}
    \toprule
      & VN & VN+Eng & CVAE & CVAE+MMD & IWCAE \\
    \midrule
    Parameter count & 270,840 & 270,840 & 364,216 & 364,216 & 413,720 \\
    Training compute & 36.420 & 70.580 & 43.960 & 60.43 & 112.82 \\
    Inference cost & 0.02 & 0.77 & 0.41 & 0.39 & 0.67 \\
     \bottomrule
    \end{tabular}
    \end{table}

\subsubsection{4D flow MRI super-resolution}\label{sec:supp_real_data_4df}

\begin{figure}%[h!]
    \begin{center}
        \begin{tabular}{c}				            \psfig{figure=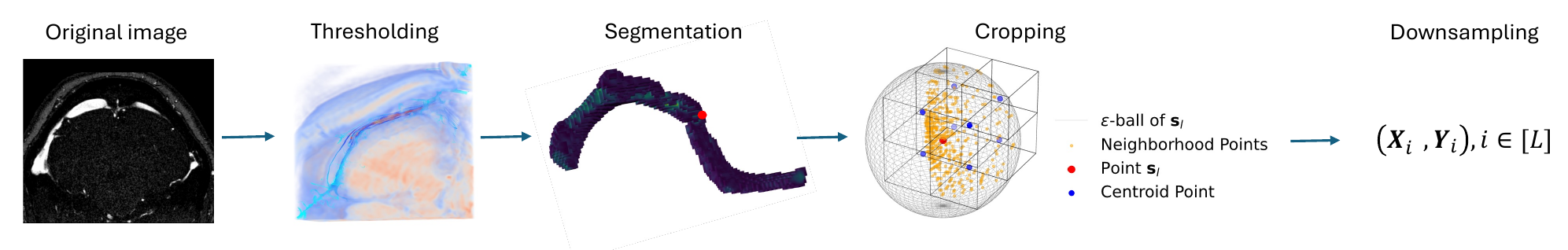,width=1.0\textwidth,angle=0} 
        \end{tabular}
	\end{center}    
    \caption{llustration of preprocessing procedure for CFD data.}
    \label{fig:4df_preprocessing}
\end{figure}

For 4D Flow MRI super-resolution, we learn a mapping from low-resolution to high-resolution velocity fields using CFD data and their downsampled counterparts, and then apply the learned model to upsample 4DF data. Both CFD and 4DF data are three-dimensional velocity fields defined on irregular vascular geometries. Following \citet{wen2026distributional}, we extract the vessel of interest, isolate the intravascular velocity field, and select local spatial regions. An $\epsilon$-ball-based cropping procedure is then used to convert each local spherical neighborhood into a regular cubic patch, as illustrated in Figure~\ref{fig:4df_preprocessing}. For CFD data, each high-resolution patch is downsampled $L$ times to generate paired training samples, with $\b X_i$ denoting the low-resolution input and $\b Y_i$ the corresponding high-resolution target.

For the representation mappings, we use the linear mapping in Example~\ref{exp:tau_linear} for the aneurysmal vascular geometry. Since each cubic patch satisfies $\b X \in \R^{3 \times 16 \times 16 \times 16}$, we set $\b B \in \R^{3 \times 16 \times 16 \times 16}$, so that the mapping preserves the input dimension: $\tau(\b X) \in \R^{3 \times 16 \times 16 \times 16}$. For the non-aneurysmal vascular geometry, we instead use the CNN-based mapping in Example~\ref{exp:tau_cnn}, which likewise preserves the dimensionality of $\b X$.

\begin{example}[CNN-based representation mapping]\label{exp:tau_cnn}
    Let $\b X \in \R^{C\times D\times H\times W}$ denote a multi-channel three-dimensional input representation, where $C$ is the number of input channels and $D$, $H$, and $W$ denote the spatial dimensions. In our implementation, $C=3$ and $D=H=W=16$. Consider a three-layer convolutional network $g_{\bm{\omega}}:\R^{C\times D\times H\times W} \rightarrow \R^{C\times D\times H\times W}$. The input-dependent multiplicative gate is defined as
    \begin{align}
        \b G_{\bm{\omega}}(\b X) = \b 1+\alpha\tanh\left(g_{\bm{\omega}}(\b X)\right),
    \end{align}
    where $\alpha>0$ controls the maximum magnitude of the
    representation perturbation. The class of CNN-based representation
    mappings is
    \begin{align}
        \cT = \left\{ \tau_{\bm{\omega}}(\b X) = \b G_{\bm{\omega}}(\b X)\odot\b X : \bm{\omega}\in\bm{\Omega} \right\},
    \end{align}
    where $\odot$ denotes elementwise multiplication and
    $\alpha=0.1$.
\end{example}

We compare the proposed IWCAE framework with the following super-resolution methods:
\begin{enumerate}
    \item \textbf{3D U-Net}: the 3D U-Net architecture of \citet{cciccek20163d}.    
    \item \textbf{DSR}: the distributional super-resolution (DSR) framework proposed by \citet{wen2026distributional}, implemented using the same 3D U-Net backbone.
    \item \textbf{4DFlowNet}: the 4DFlowNet model for 4D Flow MRI super-resolution proposed by \citet{ferdian20204dflownet}.   
    \item \textbf{Bagging}: the ensemble-based 4D Flow MRI super-resolution method proposed by \citet{ericsson2024generalized}.   
    \item \textbf{IWCAE}: the proposed importance-weighted conditional autoencoder, in which the conditional decoder $p_{\bm{\theta}_1}(\b y \mid \tau(\b x), \b z)$ is parameterized by a 3D U-Net architecture.
\end{enumerate}

For the decoder $p_{\bm{\theta}_1} \left(\b Y \mid \tau(\b X), \b z \right)$, we use a 3D U-Net backbone and set the latent dimension to $d=64$, so that $\b z \in \R^{64}$. The latent variable $\b z$ is incorporated at the bottleneck of the 3D U-Net. Specifically, $\b z \in \R^{64}$ is projected to 256 channels, broadcast across the $4\times4\times4$ bottleneck grid and concatenated with the 3D U-Net bottleneck representation. The conditional prior encoder $p_{\bm{\theta}_2}(\b z \mid \tau(\b X))$ is a residual 3D CNN comprising one stem block and three downsampling blocks to parameterize the mean and log-variance of a 64-dimensional diagonal Gaussian distribution. The posterior encoder $q_{\bm{\gamma}}(\b z \mid \tau(\b X), \b Y)$ uses the same residual 3D CNN backbone as the prior encoder, but it first concatenates the transformed input $\tau(\b X)$ and target $\b Y$ along the channel dimension. The inference decoder $q_{\bm{\varphi}}(\b z \mid \tau(\b X))$ has the same architecture as the prior encoder $p_{\bm{\theta}_2}(\b z \mid \tau(\b X))$.

The model is trained for 200 epochs by using the Adam optimizer with a learning rate $10^{-4}$ and zero weight decay. The importance sample size is $K=5$ and the regularization coefficien is $\lambda=5$. Except for hyperparameters specific to IWCAE, all remaining hyperparameters are held fixed across the five models. The SIR procedure set $L=100$ and $M=50$. The comparison of the model complexity and computational costs is shown in Table~\ref{tab:compare_4df_time}.

\graphicspath{{figs/}}

\begin{table}%[h!]
     \caption{Comparison of model complexity and computational costs for 4DF super-resolution. Training time is reported in seconds per epoch, while inference time is reported in seconds per vascular.}
    \label{tab:compare_4df_time}
    \centering
    \renewcommand{\arraystretch}{1.15}
    \setlength{\tabcolsep}{3pt}
    %\small
    \begin{tabular}{@{}cccccc@{}}
    \toprule
      & 3D U-Net & DSR & 4DFlowNet & Bagging & IWCAE \\
    \midrule
    Parameter count & 5,602,915 & 5,602,915 & 3,222,083 & 9,666,249 & 21,785,187 \\
    Training compute & 8.96 & 14.95 & 48.65 & 145.95 & 112.82 \\
    Inference cost & 0.03 & 4.54 & 22.40 & 67.20 & 3.44 \\
     \bottomrule
    \end{tabular}
    \end{table}

\section{Additional theoretical anlysis}\label{sec:additional_theorey}

This section provides additional theoretical results for IWCAE. The following theorem analyzes the proposed importance-weighted learning objective and shows that it inherits the monotonicity and asymptotic tightness properties of the importance-weighted autoencoder \citet{burda2016importance}. Consequently, as $K \to \infty$, maximizing the importance-weighted objective is equivalent to maximizing the conditional log-likelihood.

\begin{theorem}\label{thm:infinite_sample_property}
    For notational simplicity, let $\epsilon_K := \epsilon_K \left( \bm{\theta}_1, \bm{\theta}_2,  \bm{\gamma}, \tau; \b x, \b y \right)$ be defined by \eqref{eq:sample_eq1}. Then the following statements hold.
     \begin{enumerate}
        \item For all $K \ge 1$, $\epsilon_K \le \epsilon_{K+1}  \le \log \left[ p_{\bm{\theta}} \left( \b y \mid \tau(\b x) \right) \right]$;
        \item Suppose that the importance-weighted ratios $\frac{p_{\bm{\theta}_1}\left( \b y \mid \b z , \tau(\b x) \right) p_{\bm{\theta}_2} \left( \b z \mid \tau(\b x) \right)}{q_{\bm{\gamma}}\left( \b z \mid \tau(\b x), \b y \right)}$ is uniformly bounded, then $\epsilon_K$ converges to $\log \left[ p_{\bm{\theta}} \left( \b y \mid \tau(\b x) \right) \right]$ as $K \to \infty$. 
    \end{enumerate} 
\end{theorem}

\begin{proof}(of Theorem~\ref{thm:infinite_sample_property}): The proof can be divided into three parts: (i) $\epsilon_K \le \log \left[ p_{\bm{\theta}} \left( \b y \mid \tau(\b x) \right) \right]$; (ii) $\epsilon_K \ge \epsilon_m$ for $K \ge m$; and (iii) $\log \left[ p_{\bm{\theta}} \left( \b y \mid \tau(\b x) \right) \right] = \lim_{K \to \infty} \epsilon_K$ when $\frac{p_{\bm{\theta}_1}\left( \b y \mid \b z, \tau(\b x) \right) p_{\bm{\theta}_2} \left( \b z \mid \tau(\b x) \right)}{q_{\bm{\gamma}}\left( \b z \mid \tau(\b x), \b y \right)}$ is bounded. We prove them as follows.
\begin{itemize}
    \item[(i)] For $K \ge 1$, we have
    \begin{align}
        \epsilon_K & = \E_{\left(\b z_i \right)_{i=1}^K \sim Q_{\bm{\gamma}}\left(\b z \mid \tau(\b x), \b y \right)} \left[ \log \left( \frac{1}{K} \sum_{j=1}^K \frac{p_{\bm{\theta}_1}\left(\b y \mid \b z_{j}, \tau(\b x) \right) p_{\bm{\theta}_2} \left(\b z_{j} \mid \tau(\b x) \right)}{q_{\bm{\gamma}}\left(\b z_{j} \mid \tau(\b x), \b y \right)} \right) \right] \\
        & \stackrel{(a)}{\le} \log \left[ \E_{\left(\b z_i \right)_{i=1}^K \sim Q_{\bm{\gamma}}\left(\b z \mid \tau(\b x), \b y \right)} \left( \frac{1}{K} \sum_{j=1}^K \frac{p_{\bm{\theta}_1}\left(\b y \mid \b z_{j}, \tau(\b x) \right) p_{\bm{\theta}_2} \left(\b z_{j} \mid \tau(\b x) \right)}{q_{\bm{\gamma}}\left(\b z_{j} \mid \tau(\b x), \b y \right)} \right) \right] \\
        & \stackrel{(b)}{=} \log \left[ \frac{1}{K} \sum_{j=1}^K \E_{\left(\b z_i \right)_{i=1}^K \sim Q_{\bm{\gamma}}\left(\b z \mid \tau(\b x), \b y \right)} \left( \frac{p_{\bm{\theta}_1}\left(\b y \mid \b z_{j}, \tau(\b x) \right) p_{\bm{\theta}_2} \left(\b z_{j} \mid \tau(\b x) \right)}{q_{\bm{\gamma}}\left(\b z_{j} \mid \tau(\b x), \b y \right)} \right) \right] \\
        & \stackrel{(c)}{=} \log \left[ \frac{1}{K} \sum_{j=1}^K p_{\bm{\theta}}\left( \b y \mid \tau(\b x) \right) \right] = \log \left[ p_{\bm{\theta}}\left( \b y \mid \tau(\b x) \right) \right],
    \end{align}
    where (a) is implied by Jensen’s inequality, (b) comes from the $\E (a X) = a \E(X)$ for constant $a \in \R$ and $\E(X+Y) = \E(X) + \E(Y)$ and (c) is obtained by 
    \begin{align}
        & \quad \E_{\left(\b z_i \right)_{i=1}^K \sim Q_{\bm{\gamma}}\left(\b z \mid \tau(\b x), \b y \right)} \left[ \frac{p_{\bm{\theta}_1}\left(\b y \mid \b z_{j}, \tau(\b x) \right) p_{\bm{\theta}_2} \left(\b z_{j} \mid \tau(\b x) \right)}{q_{\bm{\gamma}}\left(\b z_{j} \mid \tau(\b x), \b y \right)} \right] \\
        & \stackrel{(d)}{=} \int \frac{p_{\bm{\theta}_1}\left(\b y \mid \b z, \tau(\b x) \right) p_{\bm{\theta}_2} \left(\b z \mid \tau(\b x) \right)}{q_{\bm{\gamma}}\left(\b z \mid \tau(\b x), \b y \right)} q_{\bm{\gamma}}\left(\b z \mid \tau(\b x), \b y \right) \d \b z \\
        & = \int p_{\bm{\theta}_1}\left(\b y \mid \b z, \tau(\b x) \right) p_{\bm{\theta}_2} \left(\b z \mid \tau(\b x) \right) \d \b z = p_{\bm{\theta}}\left( \b y \mid \tau(\b x) \right), \label{eq:exp_sample_fraction}
    \end{align}
    where (d) use the definition of the expectation. 

    \item[(ii)] To establish that $\epsilon_K \ge \epsilon_m$ for $K \ge m$, we first prove the following auxiliary result. Let $I \subseteq \{1,\ldots, K \}$ be a uniformly distributed random subset of cardinality $m$. Then, for any $a_1,\ldots, a_K \in \R$,
    \begin{align}
        \E_{I = \{ i_1, \ldots, i_m \}} \left( \frac{a_{i_1} + \ldots + a_{i_m}}{m} \right) = \frac{a_1 + \ldots + a_K}{K} . \label{eq:subset_exp}
    \end{align}
    To prove this, define the indicator function $\bm{1}_I(j)$, with $\bm{1}_I(j) = 1$ if $j \in I$ and 0 otherwise. Then we have
    \begin{align}
        \E \left( \frac{a_{i_1} + \ldots + a_{i_m}}{m} \right) & = \E \left[ \frac{1}{m} \sum_{j=1}^K a_j \bm{1}_I(j) \right] \stackrel{(a)}{=} \frac{1}{m} \sum_{j=1}^K a_j \E \left[ \bm{1}_I(j) \right] \\
        & \stackrel{(b)}{=} \frac{1}{m} \sum_{j=1}^K a_j \frac{m}{K} = \frac{1}{K} \sum_{j=1}^K a_j, 
    \end{align}
    where (a) is implied by $a_1,\ldots,a_K \in \R$ and (b) comes from $\E \left[ \bm{1}_I(j) \right] = \frac{m}{K}$ since $I$ has cardinality $m$. Next we prove $\epsilon_K \ge \epsilon_m$ for $K \ge m$ as follows.
    \begin{align}
        \epsilon_K & = \E_{\left(\b z_i \right)_{i=1}^K \sim Q_{\bm{\gamma}}\left(\b z \mid \tau(\b x), \b y \right)} \left[ \log \left( \frac{1}{K} \sum_{j=1}^K \frac{p_{\bm{\theta}_1}\left(\b y \mid \b z_{j}, \tau(\b x) \right) p_{\bm{\theta}_2} \left(\b z_{j} \mid \tau(\b x) \right)}{q_{\bm{\gamma}}\left(\b z_{j} \mid \tau(\b x), \b y \right)} \right) \right] \\
        & \stackrel{(a)}{=} \E_{\left(\b z_i \right)_{i=1}^K \sim Q_{\bm{\gamma}}\left(\b z \mid \tau(\b x), \b y \right)} \left[ \log \left( \E_{I = \{ i_1, \ldots, i_m \}}\frac{1}{m} \sum_{j=1}^m \frac{p_{\bm{\theta}_1}\left(\b y \mid \b z_{i_j}, \tau(\b x) \right) p_{\bm{\theta}_2} \left(\b z_{i_j} \mid \tau(\b x) \right)}{q_{\bm{\gamma}}\left(\b z_{i_j} \mid \tau(\b x), \b y \right)} \right) \right] \\
        & \stackrel{(b)}{\ge} \E_{\left(\b z_i \right)_{i=1}^K \sim Q_{\bm{\gamma}}\left(\b z \mid \tau(\b x), \b y \right)} \left[ \E_{I = \{ i_1, \ldots, i_m \}} \log \left( \frac{1}{m} \sum_{j=1}^m \frac{p_{\bm{\theta}_1}\left(\b y \mid \b z_{i_j}, \tau(\b x) \right) p_{\bm{\theta}_2} \left(\b z_{i_j} \mid \tau(\b x) \right)}{q_{\bm{\gamma}}\left(\b z_{i_j} \mid \tau(\b x), \b y \right)} \right) \right] \\
        & \stackrel{(c)}{=} \E_{\left(\b z_i \right)_{i=1}^m \sim Q_{\bm{\gamma}}\left(\b z \mid \tau(\b x), \b y \right)} \left[ \log \left( \frac{1}{m} \sum_{j=1}^m \frac{p_{\bm{\theta}_1}\left(\b y \mid \b z_{j}, \tau(\b x) \right) p_{\bm{\theta}_2} \left(\b z_{j} \mid \tau(\b x) \right)}{q_{\bm{\gamma}}\left(\b z_{j} \mid \tau(\b x), \b y \right)} \right) \right] = \epsilon_m ,
    \end{align}
    where (a) comes from \eqref{eq:subset_exp}, (b) is implied by Jensen’s inequality and (c) follows from the fact that $\left(\b z_i\right)_{i=1}^K$ are i.i.d., and hence exchangeable.
    
    \item[(iii)] Let $\bar{U}_K : = \frac{1}{K} \sum_{j=1}^K \frac{p_{\bm{\theta}_1}\left(\b y \mid \b z_{j}, \tau(\b x) \right) p_{\bm{\theta}_2} \left(\b z_{j} \mid \tau(\b x) \right)}{q_{\bm{\gamma}}\left(\b z_{j} \mid \tau(\b x), \b y \right)}$ and 
    \begin{align}
        \mu:= \E \left[ \frac{p_{\bm{\theta}_1}\left( \b y \mid \b z , \tau(\b x) \right) p_{\bm{\theta}_2} \left( \b z \mid \tau(\b x) \right)}{q_{\bm{\gamma}}\left( \b z \mid \tau(\b x), \b y \right)} \right] \stackrel{\eqref{eq:exp_sample_fraction}}{=} p_{\bm{\theta}}\left( \b y \mid \tau(\b x) \right).
    \end{align}
    When $\frac{p_{\bm{\theta}_1}\left( \b y \mid \b z , \tau(\b x) \right) p_{\bm{\theta}_2} \left( \b z \mid \tau(\b x) \right)}{q_{\bm{\gamma}}\left( \b z \mid \tau(\b x), \b y \right)}$ is bounded, according to the strong law of large numbers we have $\bar{U}_K \stackrel{\t{a.s.}}{\rightarrow} \mu$ when $K \to \infty$. Thus we have $\epsilon_K = \E \left[ \log \left( \bar{U}_K \right) \right] $ converge to $\E \left[ \log \left( \mu \right) \right] = \log \left[ p_{\bm{\theta}}\left( \b y \mid \tau(\b x) \right) \right]$ when $K \to \infty$. 
    
\end{itemize}
    
\end{proof}

\section{Proof of main reusults}\label{sec:supp_proof}

In this section, we provide proofs of the results presented in the main text.

\begin{proof}(of Theorem~\ref{thm:asym_dist_of_samply_y}): The argument consists of two parts.
\begin{enumerate}
    \item First, if latent variables are sampled from the conditional prior $p_{\bm{\theta}_2}(\b z \mid \tau(\b x_i))$, then the usual hierarchical sampling scheme generates samples from the predictive distribution. Specifically, draw
    \begin{align}
        \b z_{ij} = \mu_{_{\bm{\theta}_2}}\left( \tau(\b x_i) \right) + \sigma_{_{\bm{\theta}_2}}\left( \tau(\b x_i) \right) \odot \bm{\epsilon}^{(z)}_{ij}, \qquad \bm{\epsilon}^{(z)}_{ij}\sim \cN(\bm{0},\b I),
    \end{align}
    and then draw 
    \begin{align}
        \wh{\b y}_{ij} = \mu_{\bm{\theta}_1}\left( \tau(\b x_i), \b z_{ij} \right) + \sigma_{\bm{\theta}_1}\left( \tau(\b x_i), \b z_{ij} \right) \odot \bm{\epsilon}^{(y)}_{ij}, \qquad \bm{\epsilon}^{(y)}_{ij}\sim \cN(\bm{0},\b I).
    \end{align}
    Then $\wh{\b y}_{i1}, \ldots, \wh{\b y}_{iL} \overset{i.i.d.}{\sim} P_{\bm{\theta}}(\cdot \mid \tau(\b x_i))$.

    \item Second, if instead the latent variables are sampled from the proposal $q_{\bm{\varphi}}(\b z \mid \tau(\b x_i))$, the induced distribution of $\wh{\b y}_{ij}$ is generally not $P_{\bm{\theta}}(\cdot \mid \tau(\b x_i))$. SIR algorithm therefore uses importance weights
    \begin{align}
        w_l = \frac{r_l}{r_1+\cdots+r_L}, \qquad r_l = \frac{p_{\bm{\theta}_2}\left( \b z_{il} \mid \tau(\b x_i) \right)}{q_{\bm{\varphi}}\left( \b z_{il} \mid \tau(\b x_i) \right)},
    \end{align}
    and resamples latent particles according to these weights. This sampling-importance-resampling step corrects the proposal distribution toward the conditional prior, so the resulting predictive samples asymptotically follow $P_{\bm{\theta}}(\cdot \mid \tau(\b x_i))$. 
\end{enumerate}

We first prove the first argument. For any set $A \subseteq \cY$, we have
\begin{align}
    P_{\bm{\theta}}(Y \in A \mid \tau(X)=\tau(\b x_i)) & \stackrel{(a)}{=} \int P_{\bm{\theta}_1} \left( Y \in A \mid Z= \b z, \tau(X) = \tau(\b x_i) \right) p_{\bm{\theta}_2} \left(\b z \mid \tau(\b x_i) \right) \d \b z \\
    & \stackrel{(b)}{=} \int \left[ \int_A p_{\bm{\theta}_1} \left( \b y \mid \b z, \tau(\b x_i) \right) \d \b y \right] p_{\bm{\theta}_2} \left(\b z \mid \tau(\b x_i) \right) \d \b z \\
    & \stackrel{(c)}{=} \int_A \left[ \int p_{\bm{\theta}_1} \left( \b y \mid \b z, \tau(\b x_i) \right) p_{\bm{\theta}_2} \left(\b z \mid \tau(\b x_i) \right) \d \b z \right] \d \b y \\
    & \stackrel{(d)}{=} \int_A p_{\bm{\theta}} \left( \b y \mid \tau(\b x_i) \right) \d \b y, 
\end{align}
where (a) is implied by the law of total probability, (b) comes from the definition of probability, (c) is followed from interchangable of the integral and (d) is implied by the conditional generative model
\begin{align}
    p_{\bm{\theta}} \left( \b y \mid \tau(\b x) \right) = \int p_{\bm{\theta}_1} \left( \b y \mid \b z, \tau(\b x) \right) p_{\bm{\theta}_2} \left(\b z \mid \tau(\b x) \right) \d \b z
\end{align}
Therefore, if $\b z \sim P_{\bm{\theta}_2}(\cdot \mid \tau(\b x_i))$ and $\b y \mid Z=\b z \sim P_{\bm{\theta}_1}(\cdot \mid \b z,\tau(\b x_i))$, then $\b y \sim P_{\bm{\theta}}(\cdot \mid \tau(\b x_i))$.

We next prove the second claim. Recall that
\begin{align}
    p_{\bm{\theta}} \left( \b y \mid \tau(\b x) \right) = \int p_{\bm{\theta}_1} \left( \b y \mid \b z, \tau(\b x) \right) \frac{p_{\bm{\theta}_2} \left(\b z \mid \tau(\b x) \right)}{q_{\bm{\varphi}} \left(\b z \mid \tau(\b x) \right)} q_{\bm{\varphi}} \left(\b z \mid \tau(\b x) \right) \d \b z.
\end{align}
Suppose that $\b z_{i1}, \ldots, \b z_{iL} \sim Q_{\bm{\varphi}} \left(\cdot \mid \tau(\b x_i) \right)$ are sampled independently. Let $B \subseteq \cZ$ be a measurable set. Then, conditional on the sampled particles $\b z_{i1}, \ldots, \b z_{iL}$, for $j=1,\ldots, M$, we have
\begin{align}
    P(\b z_{i I_j} \in B \mid \b z_{i1}, \ldots, \b z_{iL}) &\stackrel{(a)}{=} \sum_{l=1}^L P(\b z_{i I_j} \in B \mid I_j=l, \b z_{i1}, \ldots, \b z_{iL}) P(I_j = l \mid \b z_{i1}, \ldots, \b z_{iL}) \\
    & \stackrel{(b)}{=} \sum_{l=1}^L P(\b z_{i l} \in B \mid \b z_{i1}, \ldots, \b z_{iL}) P(I_j = l \mid \b z_{i1}, \ldots, \b z_{iL}) \\
    & \stackrel{(c)}{=} \sum_{l=1}^L w_l \bm{1} \left\{ \b z_{il} \in B \right\} =: \wh{P}_{\bm{\theta}_2}(B \mid \tau(\b x_i)),
\end{align}
where (a) comes from the total law of probability, (b) is implied by $P(\b z_{i I_j} \in B \mid I_j=l, \b z_{i1}, \ldots, \b z_{iL}) = P(\b z_{i l} \in B \mid \b z_{i1}, \ldots, \b z_{iL})$ and (c) is followed from $P(I_j = l \mid \b z_{i1}, \ldots, \b z_{iL}) = w_l$ and $P(\b z_{i l} \in B \mid \b z_{i1}, \ldots, \b z_{iL}) = \bm{1} \left\{ \b z_{il} \in B \right\}$. 

Then we will show $\wh{P}_{\bm{\theta}_2}(B \mid \tau(\b x_i))$ converge to $P_{\bm{\theta}_2}(B \mid \tau(\b x_i))$ as $L \to \infty$. By using the fact that $w_l = r_l / \left( \sum_{j=1}^L r_j \right)$ we have
\begin{align}
    \wh{P}_{\bm{\theta}_2}(B \mid \tau(\b x_i)) = \sum_{l=1}^L \frac{r_l}{\sum_{j=1}^L r_j} \bm{1} \left\{ \b z_{il} \in B \right\} \stackrel{(a)}{=} \frac{L^{-1} \sum_{l=1}^L r_l \bm{1} \left\{ \b z_{il} \in B \right\}}{L^{-1} \sum_{j=1}^L r_j},
\end{align}
with $r_l = \frac{p_{\bm{\theta}_2}\left( \b z_{il} \mid \tau(\b x_i) \right)}{q_{\bm{\varphi}}\left( \b z_{il} \mid \tau(\b x_i) \right)}$, where (a) is implied by rearranging terms and dividing $L$ at both denominator and numerator. Since $r_l$ is bounded, the strong law of large numbers gives
\begin{align}
    \frac{1}{L} \sum_{l=1}^L r_l \bm{1} \left\{ \b z_{il} \in B \right\} & \stackrel{\t{a.s.}}{\rightarrow} \E \left[ r_l \bm{1} \left\{ \b z_{il} \in B \right\} \right].
\end{align}
Moreover,
\begin{align}
    \E \left[ r_l \bm{1} \left\{ \b z_{il} \in B \right\} \right] & = \int \frac{p_{\bm{\theta}_2}\left( \b z \mid \tau(\b x_i) \right)}{q_{\bm{\varphi}}\left( \b z \mid \tau(\b x_i) \right)} \bm{1} \left\{ \b z \in B \right\} q_{\bm{\varphi}}\left( \b z \mid \tau(\b x_i) \right) \d \b z \\
    & = \int p_{\bm{\theta}_2}\left( \b z \mid \tau(\b x_i) \right) \bm{1} \left\{ \b z \in B \right\} \d \b z = \int_B p_{\bm{\theta}_2}\left( \b z \mid \tau(\b x_i) \right) \d \b z \\
    &= P_{\bm{\theta}_2}\left( B \mid \tau(\b x_i) \right).
\end{align}
Similarly,
\begin{align}
    \frac{1}{L} \sum_{j=1}^L r_j & \stackrel{\t{a.s.}}{\rightarrow} \E(r_j)
\end{align}
with
\begin{align}
    \E(r_j) & = \E \left( \frac{p_{\bm{\theta}_2}\left( \b z_{ij} \mid \tau(\b x_i) \right)}{q_{\bm{\varphi}}\left( \b z_{ij} \mid \tau(\b x_i) \right)} \right) = \int \frac{p_{\bm{\theta}_2}\left( \b z \mid \tau(\b x_i) \right)}{q_{\bm{\varphi}}\left( \b z \mid \tau(\b x_i) \right)} q_{\bm{\varphi}}\left( \b z \mid \tau(\b x_i) \right) \d \b z \\
    & = \int p_{\bm{\theta}_2}\left( \b z \mid \tau(\b x_i) \right) \d \b z \stackrel{(a)}{=} 1,
\end{align}
where (a) is because $p_{\bm{\theta}_2}\left( \b z \mid \tau(\b x_i) \right)$ is a probability density over $\b z$.

Therefore, for any measurable set $B \subseteq \cZ$,
\begin{align}
    \wh{P}_{\bm{\theta}_2}(B \mid \tau(\b x_i)) \stackrel{\t{a.s.}}{\rightarrow} P_{\bm{\theta}_2} \left(B \mid \tau(\b x_i) \right)
\end{align}
as $L \to \infty$. Hence, the weighted empirical measure $\wh{P}_{\bm{\theta}_2}(\cdot \mid \tau(\b x_i))$ constructed from the proposal samples converges almost surely to the conditional prior $P_{\bm{\theta}_2} \left(\cdot \mid \tau(\b x_i) \right)$. 

Conditional on the proposal particles, the resampling indices $I_1, \ldots, I_M $ are sampled independently from $\{1, \ldots, L\}$ with probabilities $\{ w_1, \ldots, w_L \}$. Thus, the resampled particles $\b z_{i I_1}, \ldots, \b z_{i I_M}$ are asymptotically i.i.d. from $\wh{P}_{\bm{\theta}_2}(\cdot \mid \tau(\b x_i))$. Since this empirical measure converges almost surely to $P_{\bm{\theta}_2} \left(\cdot \mid \tau(\b x_i) \right)$, as $L\to\infty$, we have $\b z_{iI_1},\ldots,\b z_{iI_M} \overset{\mathrm{i.i.d.}}{\sim} P_{\bm{\theta}_2}(\cdot \mid \tau(\b x_i))$.

Combining this result with the first part of the proof, which shows that
\begin{align}
    \b z \sim P_{\bm{\theta}_2}(\cdot \mid \tau(\b x_i)), \qquad \b y \mid \b z \sim P_{\bm{\theta}_1} (\cdot \mid \b z,\tau(\b x_i))
\end{align}
induces the predictive distribution $P_{\bm{\theta}}(\cdot \mid \tau(\b x_i))$, we conclude that, as $L\to\infty$, $\wh{\b y}_{i1}, \ldots, \wh{\b y}_{iM}$ are asymptotically i.i.d. from $P_{\bm{\theta}}(\cdot \mid \tau(\b x_i))$.

%we conclude that the samples generated by Algorithm~\ref{alg:SIR_samping_method} asymptotically follow $P_{\bm{\theta}}(\cdot \mid \tau(\b x_i))$. This completes the proof.

\end{proof}

\begin{proof}(of Corollary~\ref{coro:valid_prediction_inerval}):
By Theorem~\ref{thm:asym_dist_of_samply_y}, the samples generated by SIR algorithm asymptotically follow $P_{\bm{\theta}} (\cdot\mid \tau(\b x_i))$. Consequently, as $L,M\to\infty$, the empirical distribution function
\begin{align}
    \wh{F}_{\bm{\theta},M}(y \mid \tau(\b x_i)) = \frac{1}{M}\sum_{j=1}^M \bm{1} \{\wh{y}_{ij}\le y\}
\end{align}
converge to $F_{\bm{\theta}}\left(y \mid \tau(\b x_i) \right)$. 

By the assumed continuity and local strict monotonicity of $F_{\bm{\theta}}(\cdot \mid \tau(\b x))$, the corresponding estimated quantiles satisfy
\begin{align}
    \hat{q}_{\beta}\left(\tau(\b x) \right) %\stackrel{\t{a.s.}}{\longrightarrow} 
    \longrightarrow
    q_{\beta,\bm{\theta}}\left( \tau(\b x) \right), \qquad \beta \in \{\frac{\alpha}{2}, 1-\frac{\alpha}{2} \},
\end{align}
as $L, M \to \infty$, where $q_{\beta,\bm{\theta}}\left( \tau(\b x) \right)$ denotes the $\beta$-th quantile estimated by $F_{\bm{\theta}} \left(\b y \mid \tau(\b x_i) \right)$. Hence
\begin{align}
    \wh{C}_{1-\alpha}\left( \tau(\b x) \right) \to C_{1-\alpha}\left( \tau(\b x) \right) = \left[ q_{\alpha/2,\bm{\theta}}\left( \tau(\b x) \right), q_{1-\alpha/2,\bm{\theta}}\left( \tau(\b x) \right) \right].
\end{align}
Since $F_{\bm{\theta}}\left( \cdot \mid \tau(\b x) \right)$ is continuous,
\begin{align}
    P_{\bm{\theta}} \left( Y\in C_{1-\alpha}\left( \tau(\b x) \right) \mid \tau(X)=\tau(\b x) \right) = 1-\alpha.
\end{align}
Hence
\begin{align}
    \lim_{L,M\to\infty} P_{\bm{\theta}} \left( Y\in \wh{C}_{1-\alpha}\left( \tau(\b x_i) \right) \mid \tau(X)= \tau(\b x_i) \right) = 1-\alpha,
\end{align}
this proves the claim.
    
\end{proof}

\end{document}